\documentclass[10pt,twocolumn,letterpaper]{article}
\ifdefined\pdfminorversion\pdfminorversion=7\fi
\usepackage[pagenumbers]{iccv}

\usepackage{tikz,flushend,needspace,fancyhdr}
\usepackage[pass]{geometry}
\usepackage{microtype}
\raggedend
\definecolor{iccvblue}{rgb}{0.21,0.49,0.74}
\usepackage[pagebackref,breaklinks,colorlinks,allcolors=iccvblue]{hyperref}
\hypersetup{pdftitle={ActMirror: Agentic Real2Sim Reconstruction from Monocular Manipulation Videos},pdfauthor={Tianyu Xiong, Yi Lu, Qiu Shen, Xun Cao}}

\title{ActMirror: Agentic Real2Sim Reconstruction\\from Monocular Manipulation Videos}
\author{Tianyu Xiong\qquad Yi Lu\qquad Qiu Shen\textsuperscript{*}\qquad Xun Cao\\[3pt]{\normalsize School of Electronic Science and Engineering, Nanjing University\qquad{\footnotesize\textsuperscript{*}Corresponding author}}\\[1pt]
  {\normalsize\href{https://bear-ty.github.io/ActMirror_page/}{\textcolor[HTML]{145D70}{{\fontencoding{T1}\fontfamily{phv}\selectfont https://bear-ty{}.github.io/ActMirror\_page/}}}}}
\ifdefined\pdfsuppresswarningpagegroup\pdfsuppresswarningpagegroup=1\fi
\begin{document}\microtypesetup{activate=false}
\twocolumn[{%
  \renewcommand\twocolumn[1][]{#1}%
  \maketitle
  \vspace*{-15pt}
  \begin{minipage}{\textwidth}
    \centering
    \captionsetup{hypcap=false}
    \includegraphics[width=\linewidth]{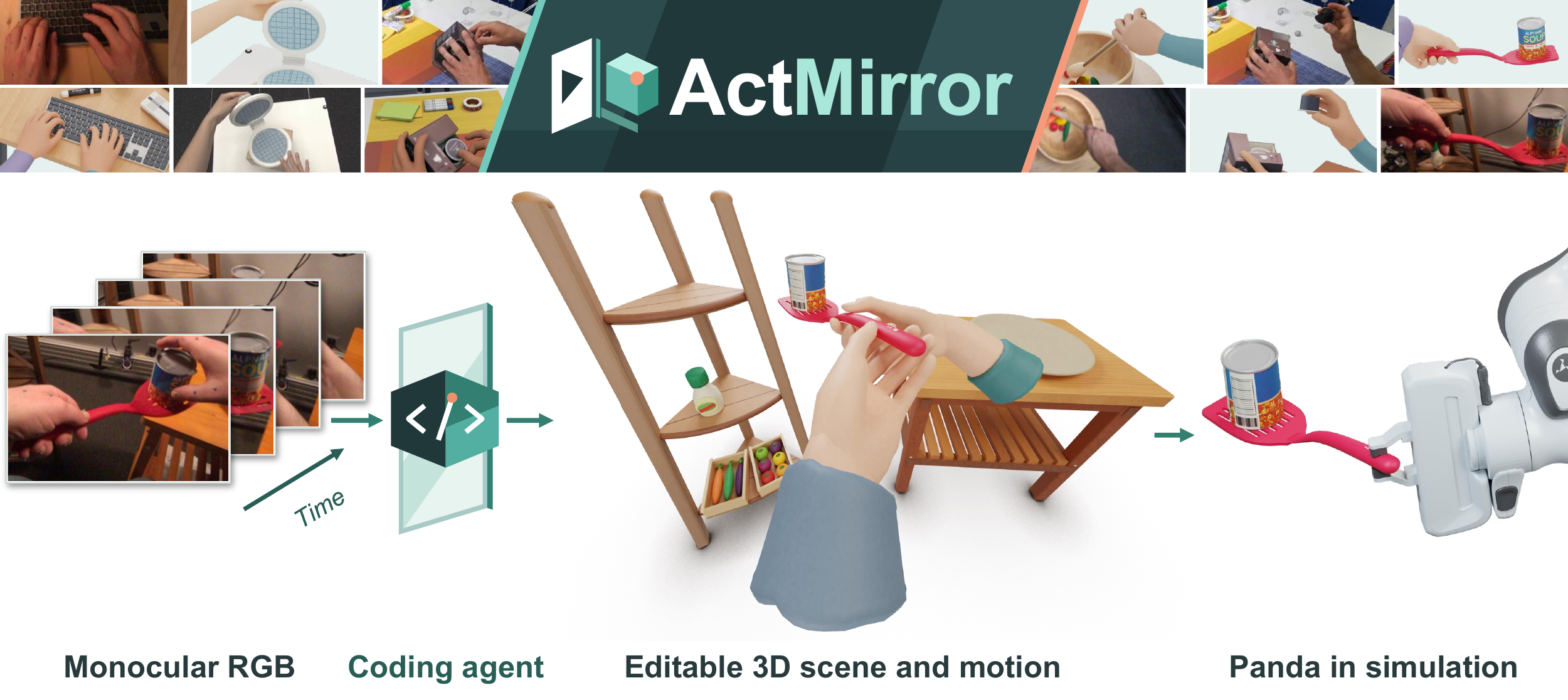}
    \captionof{figure}{\textbf{ActMirror recovers an editable workspace and synchronized motion from a monocular video.} The can and spatula move together as the demonstrator changes grip (center). We export them separately so the can is free to slide or fall when a simulated Panda learns from a one-handed carry in the same HOT3D sequence~\cite{banerjee2025hot} (right).}
    \label{fig:teaser}
  \end{minipage}\par\medskip
}]
\begin{abstract}
Reconstructing interactive 3D workspaces and object motion from monocular videos of human manipulation offers a scalable Real2Sim bridge for robot learning. Yet hands often occlude the surfaces they grasp, and the objects and constraints that matter vary across tasks. We present ActMirror, an open-ended agent harness for recovering editable scenes and synchronized hand--object motion. ActMirror pairs a specialized hand estimator with a multimodal coding agent that designs a reconstruction procedure for each video and revises geometry, solvers, or tests in response to visual and geometric feedback. Reliable hand estimates guide scene fitting, and grasp geometry in turn helps resolve wrist depth. Objects fitted jointly retain independently editable geometry and trajectories. On ten HOT3D clips, ActMirror reduces mean camera-space hand joint error from 21.38\,mm for FAH-L to 18.27\,mm. All 20 target objects pass independent edit checks. In MuJoCo, the recovered trajectories support dual-arm coordination and policy learning across layouts. We further combine an object's geometry and motion from separate videos to train a robot to perform the demonstrated task with a different grasp.
\end{abstract}
\section{Introduction}\label{sec:intro}
A person may lift a cup by pinching its rim, whereas a parallel gripper grasps its sides. The grasp changes, yet the trajectory of the cup relative to the table can guide both actions. Recovering the workspace and the paths of objects from human demonstrations would let robots practice these skills in simulation with grasps suited to their own hands.

Extracting reusable scenes from a single view, however, creates a tension between reconstruction and simulation. In Fig.~1, the demonstrator's hands obscure the handle of a slotted spatula as a soup can travels on its blade. Tracking the can and spatula together helps locate the tool during the change of grip, yet preserving that rigid attachment in simulation would hold the can in place at any tilt. To test whether a robot can carry the load, we need separate objects and geometry detailed enough to tell where the can's bottom rim rests on the blade.

Recent methods recover hands alongside dense scene pointmaps~\cite{pei2026egohsi}, jointly fit interacting surfaces~\cite{fan2024hold}, or track generated object meshes using contact anchors~\cite{shi2026agile}. Agents can refine human motion~\cite{zeng2026hmr}, adjust contact on geometric proxies~\cite{fang2026hoi}, and program physical interactions~\cite{park2026codehoi}. Bringing these capabilities together in an editable workspace calls for two complementary forms of expertise. Specialized estimators~\cite{cao2026fah,potamias2025wilor,zhang2025hawor} exploit the shared anatomy of human hands to recover a common set of MANO~\cite{romero2017mano} parameters. For the scene, even the choice of variables depends on the task. A lid may need a hinge angle, a capsule leaving its carton needs its own pose, and a tool and its load may move together for only part of the video.

We introduce ActMirror, an open-ended agent harness for Real2Sim reconstruction from monocular manipulation videos. The harness standardizes what the agent receives and what it must deliver, while leaving the modeling and fitting strategy open. Equipped with a hand estimator, modeling guidance, and tools for geometry and rendering, a multimodal coding agent decides what to model, writes custom trackers or solvers, and inspects renders from new viewpoints. In Fig.~1, an underside view exposed gaps in the metal between the spatula's slots. No adjustment to the tool pose could fill them, so the agent rewrote the blade triangulation.

When the hand and scene disagree, which should guide the other? Pulling a well-tracked hand toward a misplaced object can distort an entire reach, whereas a wrist that projects near its true image location can still err by several centimeters in depth. ActMirror gives priority to credible hand estimates, using them as spatial anchors while fitting the workspace. As objects take shape, their surfaces supply fresh evidence about the grasp, allowing the agent to correct hand poses that looked plausible in the input view.

Each reconstruction yields an episode with separate assets and trajectories. Users can replay and edit it without running the solver. On ten HOT3D clips~\cite{banerjee2025hot}, ActMirror achieves the lowest mean camera-space hand joint error (18.27\,mm) and reduces the number of hand frames with mean error above 100\,mm from 17 for FAH-L to zero. We find no mesh intersections across 5,037 hand--object pairs at recorded instants. All 20 target objects pass independent edit checks, and longer H2O sequences~\cite{kwon2021h2o} illustrate continuous tracking across phases. For the lift in our opening example, we combine a tumbler's trajectory from one video with its geometry from another, where it serves as a pen holder. The robot learns to lift it by the sides.

\Needspace{5\baselineskip}\paragraph{Contributions.}
\begin{itemize}
\item We introduce a harness that pairs specialized hand estimation with a coding agent free to design and revise the scene geometry, solver, and tests for each video.
\item We show how grasp geometry helps correct wrist depth and how preserving reliable hand estimates during fitting reduces new wrist errors while improving object placement.
\item We develop a solver-independent episode format with automated replay and edit checks. We use the resulting episodes to coordinate two arms, train policies across layouts, and combine geometry and motion from different videos for robot learning.
\end{itemize}
\section{Related Work}\label{sec:related}
\begin{table*}[t]
\centering\small
\DeclareRobustCommand{\yes}{\makebox[1em]{\ensuremath{\checkmark}}}
\DeclareRobustCommand{\partcap}{\makebox[1em]{\tikz[baseline=-.56ex]{\fill (0,.61ex) arc (90:270:.61ex) -- cycle;\draw[line width=.5pt] (0,0) circle (.61ex);}}}
\DeclareRobustCommand{\unrep}{\makebox[1em]{\textendash}}
\caption{\textbf{What can a user recover from a video?} For the cited systems, \yes{} marks a demonstrated capability, \partcap{} partial support and \unrep{} an unreported capability. Contact covers the use or prediction of contact cues, including FAH's estimates. Workspace distinguishes dense points from explicit objects and supports. Appearance refers to object colors or materials. Task metadata links actions to objects. Edits and replay use the saved result independently of the solver.}\label{tab:paradigms}
\setlength{\tabcolsep}{2pt}
\renewcommand{\arraystretch}{1.10}
\begin{tabular*}{\linewidth}{@{\extracolsep{\fill}}llccccccc@{}}
\toprule
Approach & Geometry & Workspace & \shortstack{Object\\tracks} & Articulation & Appearance & Contact & \shortstack{Task\\metadata} & \shortstack{Edit \&\\replay}\\
\midrule
Hand recovery~\cite{potamias2025wilor,zhang2025hawor,cao2026fah} & Hand mesh & \unrep & \unrep & \unrep & \unrep & \partcap & \unrep & \unrep\\
Dense hand--scene~\cite{pei2026egohsi} & Pointmaps & Dense & \unrep & \unrep & \unrep & \yes & \unrep & \partcap\\
\addlinespace[2pt]
Template tracking~\cite{ye2026whole} & Input mesh & \unrep & \yes & \unrep & \unrep & \yes & \unrep & \unrep\\
Surface fitting~\cite{fan2024hold} & Neural fields & \unrep & \yes & \unrep & \partcap & \yes & \unrep & \partcap\\
Articulated tracking~\cite{wang2026arthoi} & Part meshes & \unrep & \yes & \yes & \unrep & \yes & \unrep & \unrep\\
Asset generation~\cite{shi2026agile} & Mesh & \unrep & \yes & \unrep & \yes & \yes & \unrep & \yes\\
\midrule
\textbf{ActMirror} & Scene assets & Explicit & \yes & \yes & \yes & \yes & \yes & \yes\\
\bottomrule
\end{tabular*}
\end{table*}
\begin{figure*}[t]
\centering
\includegraphics[width=\textwidth]{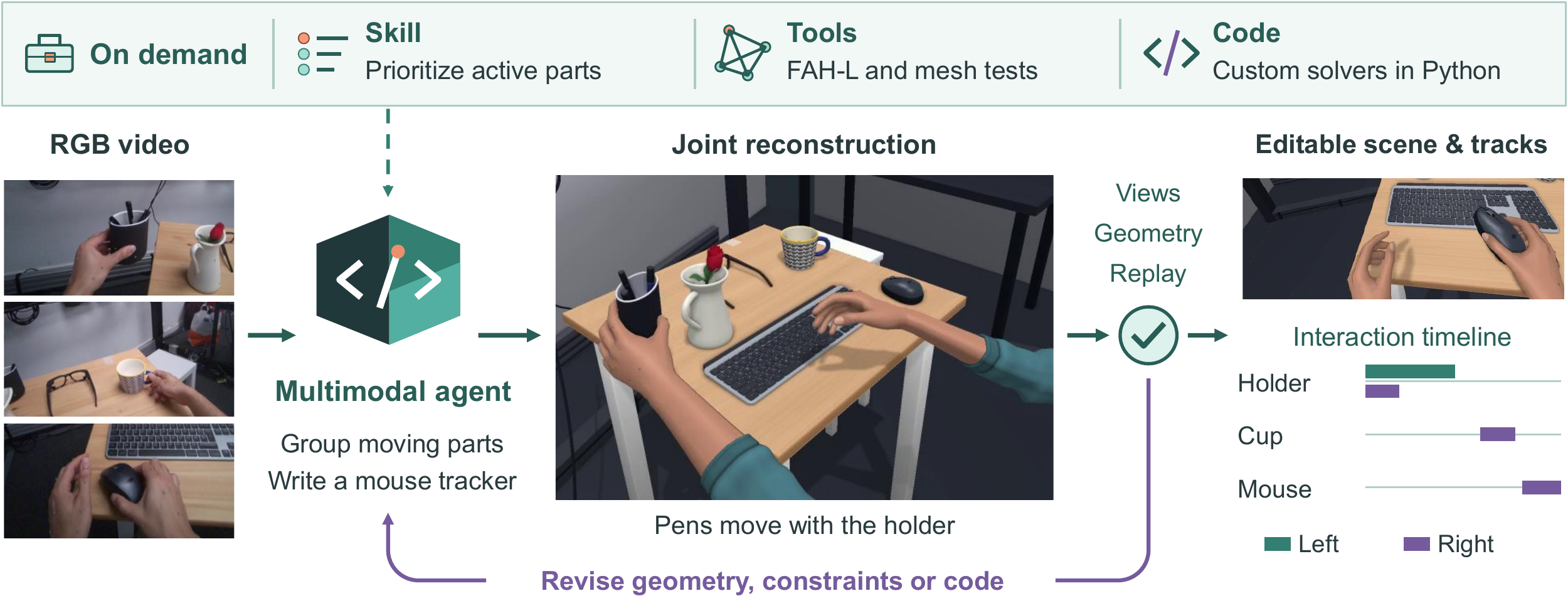}
\caption{\textbf{The ActMirror harness.} The agent groups pens with their holder, tracks the cup separately, and writes a mouse tracker. Visual and geometric checks guide revisions to the scene or code. An independent reader reopens the scene and compares the animation with the saved tracks and interaction intervals.}
\label{fig:method}
\end{figure*}
\textbf{From hands to workspaces.} Methods recover hands from crops~\cite{hamer} or jointly localize and reconstruct them~\cite{potamias2025wilor}. HaWoR~\cite{zhang2025hawor} tracks hands in world coordinates, FAH~\cite{cao2026fah} estimates contact, and EgoHSI3R~\cite{pei2026egohsi} also recovers scene pointmaps. Editing requires knowing which parts can move independently (Table~1).

\textbf{Contact and object structure.} Datasets capture contact on object surfaces~\cite{cp} and during whole-body motion~\cite{grab}. Contact can guide hand fitting~\cite{opt} or constrain both surfaces~\cite{cpf}. WHOLE~\cite{ye2026whole} uses an object template and metric camera poses. RGB-D methods can recover shape during tracking~\cite{bundle} or estimate pose from reference views~\cite{found}. From video, HOLD~\cite{fan2024hold} jointly fits a hand and an unknown object, and ArtHOI~\cite{wang2026arthoi} tracks articulated parts. AGILE~\cite{shi2026agile} generates textured assets, tracks them using contact anchors, and supports export and playback. In a workspace with several objects, we also model their supports and how the constraints between them change over time.

\textbf{What can an agent revise?} Agents can act on observations~\cite{react}, call visual tools from programs~\cite{viper}, and revise code after execution~\cite{yang2024swe}. In embodied tasks, generated code can express skills~\cite{wang2024voyager}, policies~\cite{cap}, spatial objectives~\cite{huang2023voxposer}, and rewards~\cite{ma2024eureka}. For reconstruction, agents can model articulated assets~\cite{art}, refine human motion~\cite{zeng2026hmr}, adjust contact on a geometric proxy~\cite{fang2026hoi}, or program hand--object interactions~\cite{park2026codehoi}. In ActMirror, the agent can revise the scene, solver, and tests together. The assets remain editable without the generated code.

\textbf{Evaluation and reuse.} Benchmarks cover hand and object poses~\cite{dexycb,honn}, bimanual articulation~\cite{fan2023arctic}, and egocentric actions~\cite{hoi4d}. Like EgoHOIR~\cite{wu2026egohoir}, we distinguish coverage from hand accuracy and measure hand--object geometry in a common frame. We also test editing and replay. MimicGen~\cite{mimic} adapts robot demonstrations to new scenes, while DexMV~\cite{dexmv} and DexCap~\cite{dexcap} use human motion. We use object paths to adapt the grasp itself.
\Needspace{7\baselineskip}
\section{ActMirror}\label{sec:method}
Given monocular RGB frames $I_t$, camera intrinsics $K_t$, and timestamps $\tau_t$ for $t=1,\ldots,N$, we reconstruct an editable 3D workspace with synchronized hand, object, and camera trajectories. The camera can be egocentric or external, fixed or moving. The agent identifies the objects, supports, and occluders that matter to the action and tracks how their roles change.

\subsection{An open-ended reconstruction harness}\label{sec:harness}
\begin{figure*}[t]
\centering
\includegraphics[width=\textwidth]{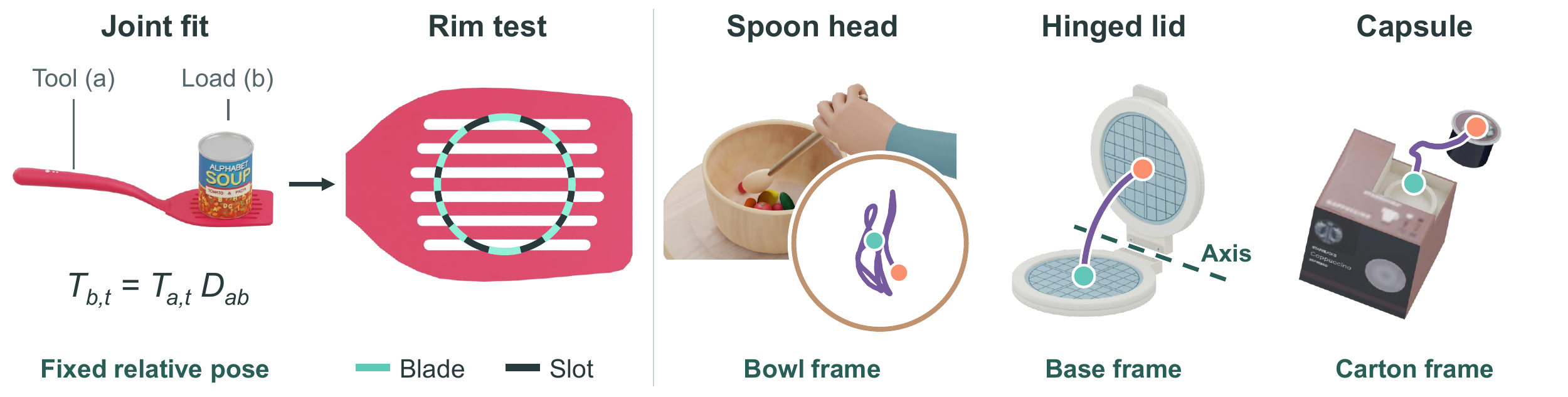}
\caption{\textbf{Shared motion and support} (left). The agent jointly fits the tool $a$ and load $b$. We project the can's bottom rim onto the blade to distinguish solid support from slots. \textbf{Object-relative paths} (right). We trace a spoon, lid and capsule in three demonstrations from start (mint) to finish (coral), each at its own scale. The circle shows the mean bowl radius and the dashed line marks the hinge axis.}
\label{fig:relative}
\end{figure*}

ActMirror gives the agent a common starting point for problems that may require very different solutions (Fig.~2). A reconstruction skill summarizes modeling priorities, common failure modes, and ways to check a fit. FAH-L~\cite{cao2026fah} supplies initial MANO~\cite{romero2017mano} hand estimates, and shared tools support mesh queries and rendering from arbitrary viewpoints. The agent can combine these resources with trackers, solvers, and tests it writes on demand in Python, C++, or Blender's scripting environment.

The level of detail follows the action. A shelf may supply landmarks for camera tracking until a hand places an object on it, at which point its height and extent matter. In Fig.~1, the agent used background features to estimate camera motion, set scale from hand shape and an assumed can diameter of 62\,mm, and modeled the blade down to its slots.

Regardless of the solver, an independent program reloads each episode and tests replay and editing (Secs.~3.4--3.5). In the desk scene, a single edit tests the agent's decision to group three pens with their holder and track the mouse separately (Sec.~4.5).

\subsection{Hand--object reasoning and shared motion}\label{sec:bidirectional}
\textbf{Hand priority.} A reliable hand pose helps locate an occluded object. Once the object takes shape, its surface in turn constrains the hand. The agent assesses each hand separately from the first fit. When a credible wrist position, palm orientation, or finger pose conflicts with the scene, it first checks the camera, object geometry and pose, and supports. If occlusion, tracking failure, or evidence from the scene casts doubt on a hand estimate, the agent can refit the affected interval or discard the estimate.

For a pitcher, the agent used the projected thumb and handle to constrain object pose. As a cup approached the camera in another clip, it temporarily dropped the hand constraint and relied on the silhouette. During a tumbler handoff, it placed thumb and index finger targets on opposite sides of the rim to constrain wrist depth along the viewing ray.

\textbf{Shared motion.} Shared motion between objects can likewise constrain their poses during occlusion. Let $T_{o,t}=(R_{o,t},d_{o,t})\in\mathrm{SE}(3)$ map object $o$ into the world at time $\tau_t$, so that $T_{o,t}q=R_{o,t}q+d_{o,t}$ for a local point $q\in\mathbb{R}^3$. The pose of $b$ in the frame of $a$ is \begin{equation} D_{ab,t}=T_{a,t}^{-1}T_{b,t}.\label{eq:coupling}\end{equation}

When a load rides on a tool without slipping, a single constant transform $D_{ab,t}=D_{ab}$ suffices over that interval, so visual observations of either object constrain both. A hinged lid needs only one angle per frame given its axis and rest pose, whereas a capsule leaving its carton needs an independent pose (Fig.~3).

\subsection{Diagnosing and revising reconstructions}\label{sec:case}

A reconstruction can match the input frames closely while still misrepresenting how objects touch or move. By comparing renders with the video and inspecting the scene from new viewpoints, the agent can trace a discrepancy to the assumptions, geometry, or tests behind a fit.

\textbf{Testing a modeling assumption.} In Fig.~1, the solver held the can fixed relative to the spatula during the carry. The fitted tracks therefore could not reveal slip. To test the assumption independently, the agent inspected the unwrapped label in the source video and found little relative motion. It applied the same smoothing transform to the tool and gripping hands to preserve the grasp.

\textbf{Revising scene geometry.} A floating can could follow the same trajectory. Inspecting the blade from below revealed gaps in the metal between the slots, prompting the agent to rewrite the triangulation. To check support, we projected the can's bottom rim onto the repaired mesh. At the instant in Fig.~3, the convex hull of rim points over solid blade triangles enclosed the center of the base.

\textbf{Revising a diagnostic test.} In the desk sequence, two consecutive frames of a mouse lift showed no visible intersection, yet finer temporal sampling exposed the thumb cutting through the mouse between frames. After the agent refitted the hand, an independent check found no right-hand intersections with the mouse at 597 quarter-frame samples. A test can also miss crossings in space. In Fig.~5, a finger triangle pierces a box wall while all three vertices lie outside, prompting the agent to add edge constraints before refitting. The agent can undo changes or keep testing within its budget.
\subsection{Editable episodes}\label{sec:episode}
For the tool and load in Eq.~(1), the agent evaluates $T_{b,t}=T_{a,t}D_{ab}$ and saves both trajectories under distinct identifiers. In each episode, \texttt{scene.json} links Blender assets to metric tracks in \texttt{motion.npz} and action intervals in \texttt{task.json}. Missing poses leave gaps on the source clock. Aligning object frames lets a mesh from one episode follow a path from another.

Let $W_{h,t}$ and $C_t$ map the wrist frame of hand $h$ and the camera frame into the world. The wrist origin is the anatomical joint and may differ from the MANO translation. We use the saved palm orientation or derive it from the wrist and the index, middle, and little finger knuckles. 

The wrist poses in camera and object coordinates are \begin{equation} W^{\mathrm{cam}}_{h,t}=C_t^{-1}W_{h,t},\quad W^o_{h,t}=T_{o,t}^{-1}W_{h,t}.\label{eq:wrist}\end{equation} During the mouse lift in Fig.~S1 the net wrist displacement is 339.8\,mm in world coordinates but only 7.0\,mm in mouse coordinates. The mouse also rotates, so the difference in world displacement magnitudes would be misleading.

The task record links each phase to its objects and hands. Overlapping grasp intervals identify a shared hold during a handoff. Users can hide both hands and retain the tool path, or request descriptions of functional features such as a hinge axis or container opening.

A contact record pairs hand vertex $i$ at world position $v_{h,i,t}\in\mathbb{R}^3$ with a surface point $q$ in the local frame of object o. A moving part uses its own transform. With coordinates in meters, the separation in millimeters is \begin{equation}g_{h,i,o,t}(q)=10^3\left\|v_{h,i,t}-T_{o,t}q\right\|_2.\label{eq:gap}\end{equation} This tracks the same point even if another becomes closer.

\subsection{Independent verification}\label{sec:verify}
A separate Blender process reopens the scene without running the solver. It checks identities and phase coverage, compares the evaluated camera, object poses, visibility, and available hand vertices with the numerical tracks, and recomputes the distances in Eq.~(3). It also checks that $q$ still lies on the intended surface. To test editing, the reader translates one root in a copy, saves and reopens it, and checks which parts follow the edit over time.

A consistent replay can still misrepresent the action, so the agent can define checks for individual phases. During a handoff, for example, at least one hand should have two fingers within 5\,mm of the handle without intersecting the tool. Either hand can satisfy the test at each measurable instant.
\section{Experiments}\label{sec:experiments}
We evaluate hand and object placement, examine how the agent revises its estimates, and test independent editing and replay on short clips and longer recordings.

\subsection{Experimental setup}
We prespecified ten 150-frame clips from distinct HOT3D~\cite{banerjee2025hot} Aria training recordings of seven people, excluding development examples such as those in Figs.~1 and 3. Each agent received a single rectified RGB stream (768 $\times$ 768), camera intrinsics, and timestamps. We withheld the list of 20 target objects and key actions, reference poses, templates, and prior solutions.

We compare camera-space hand reconstruction with EgoHSI3R~\cite{pei2026egohsi}, WiLoR~\cite{potamias2025wilor}, HaWoR's camera-space temporal stage~\cite{zhang2025hawor}, and FAH-L~\cite{cao2026fah}. All methods use the supplied intrinsics except EgoHSI3R, which estimates its own calibration. We score standard FAH-L separately from the MANO initialization available to the agent.

We ablate only the hand-priority instruction (Sec.~3.2), keeping hand predictions and tools fixed. Each run uses a fresh \texttt{gpt-6.3-astra} session at maximum reasoning effort, one RTX 3090, and an 80-minute budget. We score one completed run per clip and condition. We piloted hand priority on three clips, then examined a tumbler handoff selected for persistent wrist depth errors in FAH-L. We used fixed wording for the six subsequent clips. Table~S5 reports each group separately. The supplement lists the sources of the demonstrations.
\begin{table*}[t]
\centering\small
\caption{\textbf{Hand reconstruction on ten HOT3D clips.} Coverage and PCK include missed hands. Errors use detected hands. We weight clips equally. Distances in mm, Palm in degrees, rates in \%. $^\dagger$\,Camera-space temporal stage.}\label{tab:hands}
\begin{tabular*}{\linewidth}{@{\extracolsep{\fill}}lrrrrrrr@{}}
\toprule
Method & Coverage$\uparrow$ & Wrist$\downarrow$ & MPJPE$\downarrow$ & Rel.$\downarrow$ & PA$\downarrow$ & Palm$\downarrow$ & PCK@50$\uparrow$ \\
\midrule
EgoHSI3R & 97.01 & 47.93 & 49.67 & 17.18 & 7.17 & 8.97 & 57.23 \\
WiLoR & 95.28 & 44.84 & 51.60 & 20.23 & 6.69 & 10.10 & 49.20 \\
HaWoR$^\dagger$ & 95.28 & 21.39 & 19.62 & 12.55 & 5.42 & 6.39 & 93.16 \\
FAH-L & \textbf{100.00} & 20.69 & 21.38 & \textbf{8.91} & \textbf{4.58} & \textbf{4.88} & 94.93 \\
\midrule
\textbf{ActMirror} & \textbf{100.00} & \textbf{18.81} & \textbf{18.27} & 11.38 & 5.55 & 6.34 & \textbf{98.03} \\
\bottomrule
\end{tabular*}
\end{table*}
\begin{table*}[t]
\centering\small
\caption{\textbf{Hand priority and scene revision on ten HOT3D clips.} Compare final scenes across conditions to assess hand priority. Within each run, Draft is the first playable scene and Final the result after review. Distances in mm, rates in \%.}
\label{tab:joint}
\setlength{\tabcolsep}{2.0pt}
\begin{tabular*}{\linewidth}{@{\extracolsep{\fill}}llrrrrrrrrr@{}}
\toprule
& & \multicolumn{3}{c}{Hand motion} & \multicolumn{3}{c}{Object geometry} & \multicolumn{3}{c}{Interaction} \\
\cmidrule(lr){3-5}\cmidrule(lr){6-8}\cmidrule(l){9-11}
Condition & Stage & Wrist$\downarrow$ & MPJPE$\downarrow$ & Z-Out@50$\downarrow$ & Surf.$\downarrow$ & W-Surf.$\downarrow$ & View$\uparrow$ & Cross.$\downarrow$ & C-IoU$\uparrow$ & V-F1$\uparrow$ \\
\midrule
w/o hand priority & Draft & 27.65 & 26.32 & 8.62 & 15.98 & 18.48 & 76.57 & 29.57 & 92.01 & 48.69 \\
 & Final & 29.21 & 27.04 & 12.66 & 16.42 & 19.37 & 76.05 & 0.00 & 91.41 & 48.24 \\
\addlinespace[3pt]
ActMirror & Draft & 17.95 & 17.91 & 0.64 & 13.24 & 13.82 & 78.03 & 27.32 & 92.66 & 49.52 \\
 & \textbf{Final} & 18.81 & 18.27 & 0.60 & 13.15 & 13.73 & 78.49 & 0.00 & 92.34 & 48.75 \\
\bottomrule
\end{tabular*}
\end{table*}

\subsection{Metrics}
\textbf{Hand motion.} A hand frame is one hand at one recorded instant. We require a valid MANO reference, at least 10\% visibility, and a median vertex position projecting inside the image at depth above 5\,cm. Coverage (\%) measures the fraction of eligible hand frames with predictions. The percentage of correct keypoints (PCK@50, \%) counts joints within 50\,mm, with 21 misses for an undetected hand.

For detected hands, we measure camera-space wrist error (Wrist, mm) and mean per-joint position error (MPJPE, mm) over 21 joints. We also compute MPJPE after centering each hand at its wrist (Rel., mm) or aligning by a similarity transform per hand frame (PA, mm). Palm is the angle in degrees between palm normals. \mbox{Z-Out@50} (\%) is the fraction with absolute wrist depth error above 50\,mm.

\textbf{Object geometry.} For each mesh we sample 1,536 points in proportion to triangle area across its parts. Surface error (Surf., mm) averages the two directed mean point-to-triangle distances in camera coordinates. Wrist-relative surface error (W-Surf., mm) first centers each mesh at the corresponding wrist. We also render each object in two withheld cameras and compare its full silhouette, including occluded regions, with the reference by intersection over union (View, \%).

\textbf{Interaction.} Two grasps can coincide in time yet involve different fingers. For each object we mark hand vertices within 5\,mm. We adapt contact-state IoU~\cite{dong2026hoiworld,he2025sync} (C-IoU, \%) to compare predicted and reference sets of (hand, frame) pairs with a marked vertex. Vertex F1 (V-F1, \%) also requires the same MANO vertex index. We pool hands and frames per object for the 17 objects with contact in either set. Cross. (\%) measures the fraction of hand--object pairs with intersecting triangles at recorded instants.

\textbf{Aggregation.} We weight clips equally, averaging over detected hands or objects within each clip and over cameras first for View. Raw counts pool observations across clips.
\begin{figure*}[t]
\centering
\includegraphics[width=\textwidth]{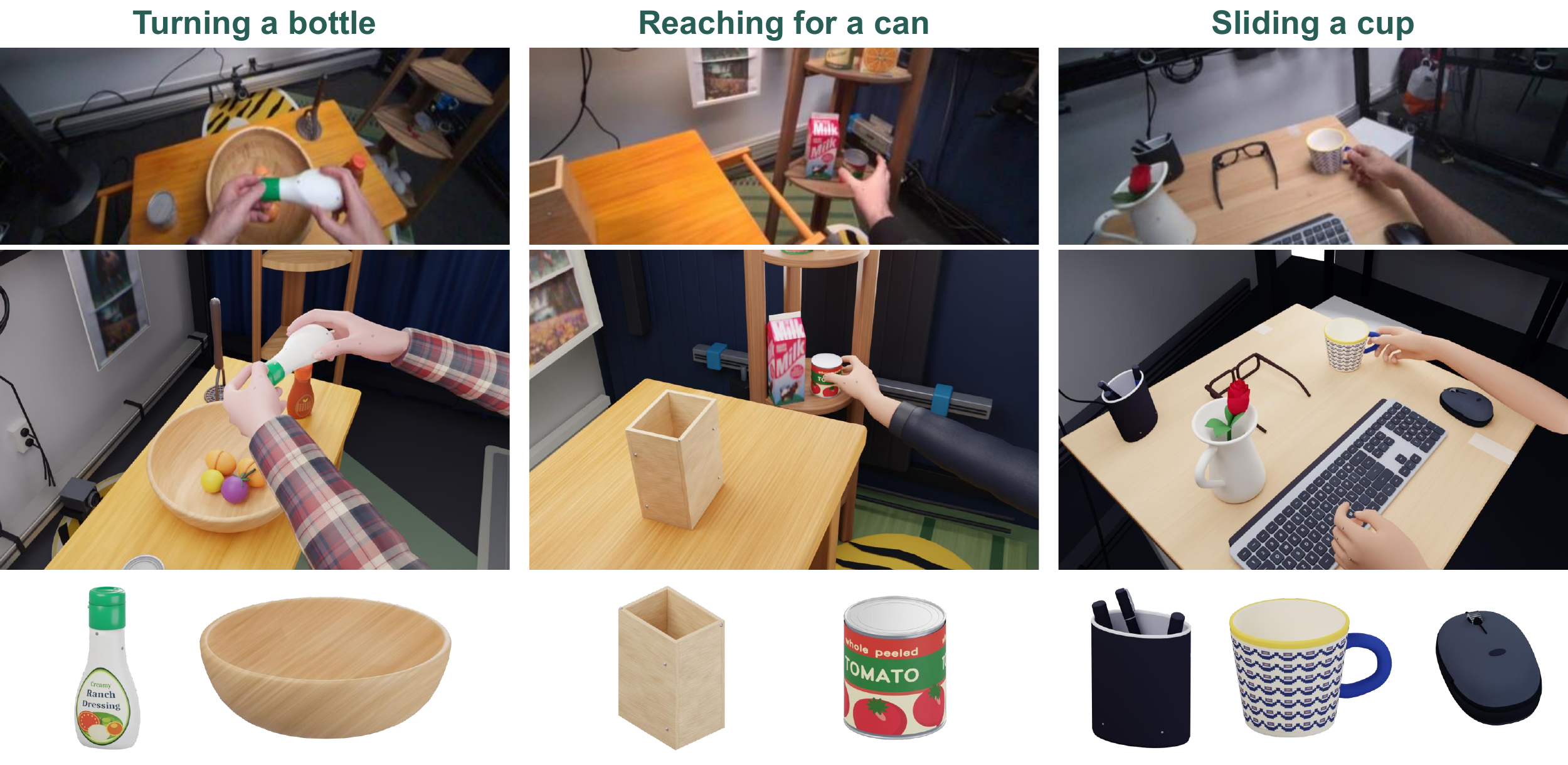}
\caption{\textbf{From a single view to separately editable objects.} Each column shows a HOT3D crop, the same instant from a new viewpoint and the objects tested for editing. We scale each asset separately. The pens move with the holder.}
\label{fig:scenes}
\end{figure*}

\subsection{Placing hands and objects in the scene}
\textbf{Camera-space hand accuracy.} ActMirror covers all 2,516 eligible hand frames and achieves the lowest camera-space MPJPE (18.27\,mm) and highest PCK@50 (98.03\%) in Table~2. On the 2,417 hand frames detected by every method, its MPJPE is 18.41\,mm. Comparing camera-space and wrist-relative errors shows that the main gain over FAH-L comes from placing the hand in the scene.

\textbf{Correcting large hand errors.} The number of hand frames with MPJPE above 50\,mm drops from 112 for FAH-L to 42 for ActMirror, and the count above 100\,mm falls from 17 to zero. A 48-frame tumbler handoff illustrates how scene context supplies information missing from the image projection. FAH-L and ActMirror project the right wrist almost equally well (median errors of 2.36 and 2.43\,pixels), yet their mean signed depth errors are $-54.79$ and $-8.65$ mm, respectively. Fitting the thumb and index finger to opposite sides of the reconstructed rim constrains wrist depth along a viewing ray that the image alone leaves ambiguous.

\textbf{Object geometry in withheld views.} Flattening each mesh along the input viewing rays preserves its silhouette in the source image. Across two withheld cameras, the reconstructed meshes reach 78.49\% silhouette IoU versus 73.60\% for this planar control, with gains on all ten clips.

\subsection{Hand priority and scene revision}
Table~3 compares final scenes across conditions to assess hand priority and tracks changes from the first playable draft to the final scene within each run.

\textbf{Preserving reliable hand estimates.} Of the 99 hand frames where FAH-L errs by more than 50\,mm in wrist depth, 88 fall within tolerance with hand priority and 87 without it. The decisive difference lies in the 2,417 hand frames where FAH-L is initially within tolerance. Without hand priority, 304 become depth outliers, compared with just 5 for ActMirror. Across all eligible frames, the clip-averaged outlier rate falls from 12.66\% to 0.60\%.

In one clip the right hand switches utensils while the left rests near the table. Without hand priority, the left wrist position error exceeds 50\,mm in all 140 eligible frames. With hand priority, it stays within 50\,mm throughout.

Hand priority improves hand MPJPE on eight clips and object surface error on six. Mean surface error falls from 16.42 to 13.15\,mm and wrist-relative surface error from 19.37 to 13.73\,mm. On the six subsequent clips, mean MPJPE drops from 28.22 to 18.28\,mm and surface error from 15.58 to 14.37\,mm (Table~S5).

\textbf{What revision changes.} Because hand priority guides fitting from the start, most of the accuracy gap is already present in the drafts (17.91 versus 26.32\,mm MPJPE). Subsequent revision chiefly changes how the fingers meet the object. Of 5,037 hand--object pairs at recorded instants, 1,123 intersect in the ActMirror drafts and none in the final scenes. Contact timing remains nearly unchanged (C-IoU of 92.66\% and 92.34\%), while V-F1 falls by 0.77 percentage points and MPJPE rises by 0.36\,mm.

Translating the initial hand to the final wrist position with the scene fixed recovers more reference contact vertices but increases crossings (Table~S1). Even checking every vertex can miss a triangle edge piercing a surface (Fig.~5).
\begin{figure}[t]
\centering
\includegraphics[width=\linewidth]{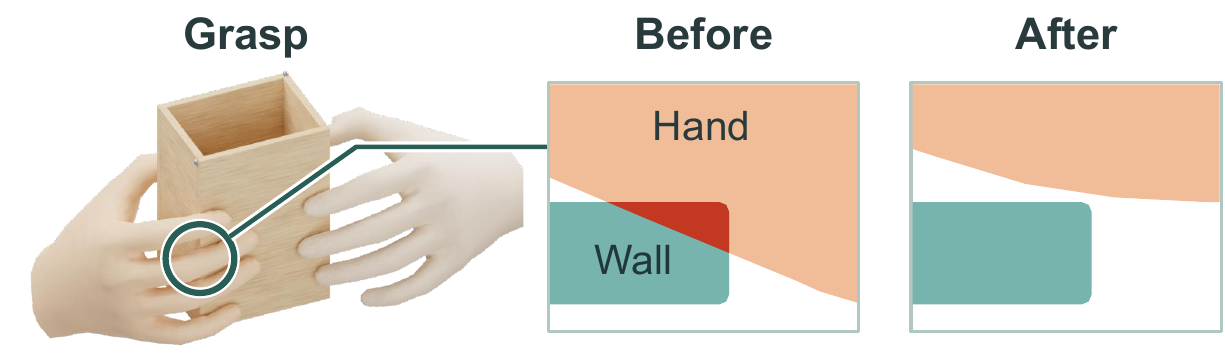}
\caption{\textbf{A crossing missed by vertex tests.} A finger triangle cuts through the box wall despite all three vertices lying outside. The two cross-sections show the same instant, plane, and scale before and after repair.}
\label{fig:boxcut}
\end{figure}

\subsection{Editing and replay}\label{sec:editing}
All 20 designated objects have complete trajectories across 3,000 object frames and pass independent edit checks. In Fig.~4, translating the pen holder moves all three pens while the cup and mouse remain fixed. Nine of ten scenes also pass independent replay. The one clip that exceeds the 2\,ms clock tolerance remains in the accuracy and editing results.
\begin{figure*}[t]
\centering
\includegraphics[width=\textwidth]{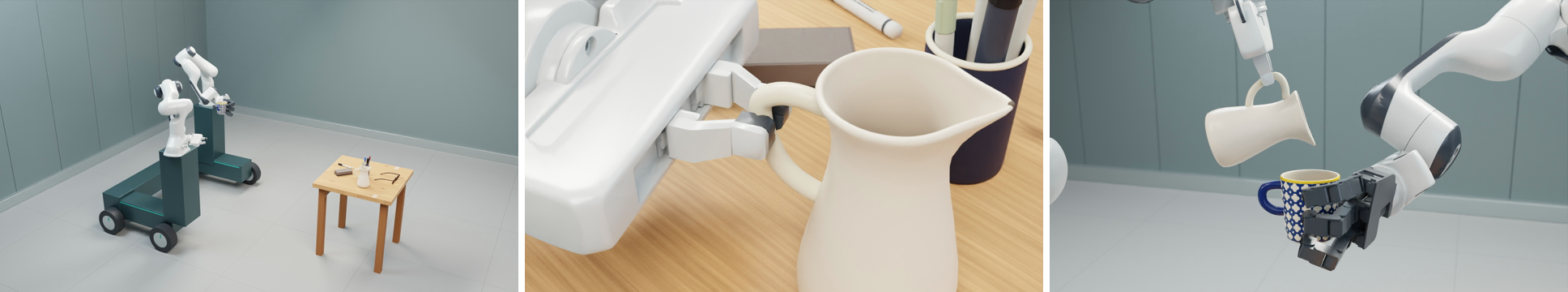}
\caption{\textbf{Coordinating two arms in simulation.} A mobile robot carries a cup to the table, grasps the pitcher, and aligns the spout with the cup. A programmed controller follows two retimed paths, moving both vessels through contact.}
\label{fig:transfer}
\end{figure*}

\subsection{Continuous manipulation across rooms}\label{sec:long}
Three H2O recordings~\cite{kwon2021h2o} show two people handling coffee capsules in three rooms over 1,792 frames. Each run used egocentric RGB, intrinsics, a nominal 30\,Hz clock, and a 160-minute budget. A single track follows each capsule through actions such as turning it over or setting it down and picking it up again.

All six objects pass independent edit checks. Blender flags right-hand--capsule overlaps, including tangencies, in 518 draft frames and none after revision. In the first recording, the capsule appears to overlap the carton opening in the input image. A side view reveals a gap between the capsule and the plane of the opening. Refitting the hand and capsule reduces this gap from 30 to 17\,mm (Fig.~S2). The input view alone leaves the timing of insertion uncertain.
\section{Reuse in Simulation}\label{sec:carry}
With object paths stored separately from human hand poses, robots can use grasps suited to their own hands. In MuJoCo~\cite{todorov2012mujoco}, we adapt grasps and specify collision shapes and physical parameters. Only the robots receive control commands, while the objects move freely under gravity and contact forces.

\textbf{Coordinating two arms.} In Fig.~6, a mobile robot with two Panda arms carries a cup 1.24\,m to bring a pitcher within reach. An Allegro hand holds the cup while a parallel gripper grasps the pitcher handle. We program the approach, retime the two recovered paths, and raise the pitcher path to clear the rim. The gripper lifts the pitcher and tilts it by $73^\circ$. Throughout the final tilt, the spout projects within 22\,mm of the center of the 42\,mm-radius opening (Fig.~S4). We measure alignment without simulating liquid. Programmed controllers also move a mouse 457\,mm with a Panda and tilt a capped bottle over a bowl with an Allegro hand.

\Needspace{4\baselineskip}\textbf{Learning from object paths.} For the carry in Fig.~1, we train a Panda arm and an Allegro hand on a virtual wrist to follow the recovered spatula path, leaving the can free to slide or fall. Each robot starts holding the handle. Varying the endpoint yields five demonstrations per robot, from which ridge regression maps the current arm or wrist coordinates, time, and goal to servo targets with fixed finger commands.

At each of four held-out goals, both robots move the tool at least 145\,mm while keeping lateral drift of the can below 1\,mm after the first 10\,ms. Opening the Allegro fingers under the same wrist policy drops both objects.

To test generalization across layouts, we vary the starting conditions and goals for four Panda tasks. We generate 49 demonstrations per task by inverse kinematics for tilting a bottle, placing a box, lifting a tumbler, and sweeping a ball with a paddle. Only the lift starts with an open gripper. On 100 held-out layouts per task, nominal replay succeeds in 0--11\% of trials and nearest-demonstration replay in 25--95\%. We train two policies per task. One predicts the full command sequence from initial conditions and goal, while the other uses behavior cloning to predict each command from the current state and goal. Both succeed on all 100 layouts for each task (Table~S3).

\textbf{Combining geometry and motion across videos.} Can a robot learn to lift a tumbler using its shape from one video and its motion from another? In the first video, the demonstrator pinches the rim. We adapt the trajectory for a parallel gripper that grasps the sides, raising the path slightly at lift-off to clear the desk. In the second video, the same tumbler serves as a pen holder (Fig.~2). Removing the pens and aligning the vessel axes lets us pair the 49 lift demonstrations from the first video with silhouettes of the reconstructed holder rendered from 11 viewpoints.

\newpage
At test time, the policy predicts the complete grasp-and-lift sequence from a single initial silhouette, the camera azimuth, and the goal. Starting with an open gripper, the Panda must grasp the reference vessel, lift it, and reach the target pose. Across three training runs on the same 100 held-out layouts, the Panda achieves 100, 99, and 100 successes (Table~S4).
\flushend
\section{Discussion and Conclusion}\label{sec:discussion}
ActMirror reconstructs editable 3D workspaces and synchronized hand--object motion from monocular video by pairing a specialized hand estimator with a multimodal coding agent. Shared tools and a solver-independent episode format let the agent tailor the geometry, solver, and checks to each scene while keeping the results accessible through a common interface.

Our experiments reveal when the agent should intervene. Grasp geometry helps correct large wrist depth errors that a single view can conceal. Yet the main benefit of hand priority comes from preserving accurate hand estimates, which in turn helps the agent place objects more precisely. Assessing the reliability of individual parts of the hand could help when the wrist leaves the image but the fingers remain visible.

For robot learning, the value of a demonstration extends beyond the grasp used to perform it. Objects tracked together can move independently in simulation, and a robot can learn a task from geometry and motion recovered from different videos. Our simulations currently rely on manually adapted grasps and physical parameters. Automating grasp adaptation after workspace edits and transferring learned policies to physical robots are natural next steps toward turning everyday human video into a practical resource for embodied learning.
\clearpage
\flushend

\clearpage
\newgeometry{twocolumn=false,margin=0.82in,top=.8in,bottom=.82in,headheight=16pt,headsep=15pt}
\onecolumn\hypersetup{hidelinks}
\microtypesetup{activate=true}
\definecolor{pine}{HTML}{285E56}\definecolor{ink}{HTML}{21383B}
\pagestyle{fancy}\fancyhf{}\fancyhead[L]{\sffamily\bfseries\color{pine}ActMirror}\fancyhead[R]{\sffamily\small\color{ink}Supplementary Material}
\fancyfoot[C]{\sffamily\small\thepage}
\setlength{\parindent}{0pt}\setlength{\parskip}{5pt}\renewcommand{\arraystretch}{1.13}
\newcommand{\pagehead}[1]{{\par\color{ink}\sffamily\bfseries\fontsize{20}{23}\selectfont #1\par}\vspace{2pt}}
\newcommand{\subhead}[1]{\par\vspace{4pt}{\sffamily\bfseries\large\color{pine}#1}\par\nobreak}
\newcommand{\lead}[1]{\textbf{#1}\enspace}
% Supplementary tables are embedded.
\normalfont\normalsize
\setlength{\parskip}{3pt}
{\color{ink}\sffamily\begingroup\setlength{\parskip}{0pt}
\textbf{Tianyu Xiong\qquad Yi Lu\qquad Qiu Shen\textsuperscript{*}\qquad Xun Cao}\\[2pt]
{\small School of Electronic Science and Engineering, Nanjing University\qquad{\footnotesize\textsuperscript{*}Corresponding author}}\par\endgroup}
\vspace{2pt}
\pagehead{Reading a manipulation in object coordinates}
In the desk reconstruction, a mouse moves across the front of the keyboard. How much of the wrist motion comes from carrying the mouse, and how much does the wrist move relative to it? An episode lets us ask both questions after the agent has finished.

\subhead{A query that requires no reconstruction code}
In the desk episode, \texttt{scene.json} links the mouse to its world rotation and translation arrays in \texttt{motion.npz}. Each rotation maps local axes into the world. The joint array stores world positions in meters, with the right hand first and the anatomical wrist at joint zero. The action intervals in \texttt{task.json} use inclusive, one-based frame numbers. The lift starts at frame 135 and continues through the end of this clip.

\begingroup\small\setlength{\topsep}{1pt}
\begin{verbatim}
import numpy as np
with np.load("motion.npz", allow_pickle=False) as z:
    s = slice(134, 150)
    assert z["hands"][0] == "R" and z["valid"][s, 0].all()
    R, p = z["Mouse_R"][s], z["Mouse_T"][s]
    wrist = z["J"][s, 0, 0]
    local = np.einsum("tji,tj->ti", R, wrist - p)
    for x in (p, wrist, local):
        print(round(float(1000 * np.linalg.norm(x[-1] - x[0])), 1))
\end{verbatim}
\endgroup
{\centering
\begin{tikzpicture}[x=557pt,y=.167pt,font=\sffamily\small]
\colorlet{mouse}{pine}\colorlet{world}{violet!75!black}\definecolor{local}{HTML}{AD4E30}
\foreach \k in {0,200,400}{
  \draw[black!16] (0,\k) -- (.5,\k);
  \node[anchor=east] at (0,\k) {\k};
}
\foreach \t in {0.0,0.1,0.2,0.3,0.4,0.5}{\node[anchor=north] at (\t,-8){\t};}
\node[anchor=east] at (0,521){mm};
\node[anchor=west] at (.523,-58){Elapsed time (s)};
\draw[mouse,line width=1.35pt,line join=round] plot coordinates {(0.000000,0.000000) (0.033361,8.747141) (0.066688,24.056014) (0.100015,46.687012) (0.133343,76.368901) (0.166670,113.813322) (0.199998,159.587897) (0.233371,209.379263) (0.266687,260.373898) (0.300021,309.908305) (0.333355,352.146001) (0.366673,385.067761) (0.400002,410.442055) (0.433334,428.816024) (0.466695,440.841524) (0.500023,450.097615)};
\draw[world,line width=1.35pt,line join=round] plot coordinates {(0.000000,0.000000) (0.033361,4.564935) (0.066688,11.871833) (0.100015,23.095663) (0.133343,39.253510) (0.166670,63.060387) (0.199998,95.392433) (0.233371,133.743988) (0.266687,175.396790) (0.300021,215.717072) (0.333355,249.744690) (0.366673,276.553284) (0.400002,298.431854) (0.433334,316.053253) (0.466695,329.059784) (0.500023,339.764008)};
\draw[local,line width=1.35pt,line join=round] plot coordinates {(0.000000,0.000000) (0.033361,4.034880) (0.066688,8.052126) (0.100015,11.996056) (0.133343,14.099887) (0.166670,13.245283) (0.199998,10.091951) (0.233371,6.425907) (0.266687,2.410268) (0.300021,2.123751) (0.333355,4.638154) (0.366673,5.557096) (0.400002,6.221051) (0.433334,7.187701) (0.466695,7.176929) (0.500023,7.045208)};
\node[anchor=west,mouse] at (.515,467){Mouse in world};
\node[anchor=west,world] at (.515,335){Wrist in world};
\node[anchor=west,local] at (.515,63){Wrist in mouse frame};
\end{tikzpicture}\par}
\lead{Figure S1.}Distance from each point's position at the start of the lift, using the saved timestamps. The mouse origin travels a net \textbf{450.1\,mm}. The wrist displacement is \textbf{339.8\,mm} in world coordinates and \textbf{7.0\,mm} in mouse coordinates. The mouse also rotates. Subtracting the two world displacement magnitudes would therefore give a misleading estimate of relative motion. Starting earlier, while the fingers are still closing, raises the relative displacement to 67.5\,mm over the last 29 frames. In the shorter interval, wrist motion relative to the mouse peaks at 14.1\,mm before falling back to 7.0\,mm.

\subhead{What follows an edit?}
The pen holder and the three pens share a hierarchy in the saved scene. Each pen also has its own world trajectory. A reader can query that trajectory directly. Applying the parent transform a second time would move the pen twice. In a scene editor, translating the holder instead moves its descendants through the hierarchy.

\lead{Independent check.}For the reported edit test, a separate program translated one designated root by $(11,-8,4)$\,mm in a copy, saved it and reopened it. At every frame it checked the expected displacement of the selected assembly and verified that other objects stayed put. The check covers node origins and up to five vertices per mesh, with a tolerance of 0.01\,mm. A rigid edit does not refit a grasp.

\lead{Video demonstration.}We pause after the holder reaches the desk. From a fixed view, we hide the hands and forearms and translate only the holder by $(-42,-102,0)$\,mm. This display edit is separate from the displacement test. Short sleeves in the desk and capsule videos are for visualization.

\subhead{When a replay needs more samples}
The agent wrote a finer test and found that the thumb intersected the mouse between two clear recorded frames. It refitted the hand and tested the interpolation. An independent reader checked the right hand against the four mouse meshes at quarter-frame intervals in the saved animation. The 150 frames give $4(150-1)+1=597$ samples including both endpoints. None intersected. Reading only the arrays at the recorded instants would miss the distinction.
\newpage
\setlength{\parskip}{5pt}
\pagehead{Separating pose, proximity and intersection}
\subhead{Changing the hand after fitting the objects}
In the ten runs without hand priority, we held the final camera and objects fixed and substituted the initial MANO hand. We also translated that hand to the final wrist position, keeping its orientation and articulation. The comparison covers 5,023 hand--object pairs with replayable initialization, 14 fewer than in the main study.

\lead{Table S1.}Pooled counts over the same pairs. A positive is a hand vertex within 5\,mm of the object. A match also requires the reference to mark that vertex on the same hand at the same instant. There are 163,047 reference positives. The last two columns count vertices, while crossings count hand--object pairs.
\par\smallskip
\begin{tabular*}{\linewidth}{@{\extracolsep{\fill}}lrrr@{}}
\toprule
Hand in the saved scene & Crossings & Predicted positives & Matches\\
\midrule
Final hand & 0 & 112,377 & 71,367 \\
Initial hand & 1,297 & 107,712 & 42,814 \\
Initial hand at final wrist & 1,642 & 131,321 & 59,001 \\
\bottomrule
\end{tabular*}
\par\smallskip
Placing the initial hand at the final wrist recovered some proximity matches but introduced more crossings. The wrist alone does not determine how the fingers surround the object. This substitution leaves no opportunity to reposition the object as the hand changes.

\subhead{Joint effect of the skill, solvers, and diagnostics}
\lead{Table S2.}Four paired runs without hand priority. Both conditions used the same model, budget, hand expert, MANO, Blender, programming environment, review and output interface. Entries show the change on adding the skill, specialized solvers and diagnostics together (with minus without).
\par\smallskip
\begin{tabular*}{\linewidth}{@{\extracolsep{\fill}}lrrrr@{}}
\toprule
Clip & MPJPE (mm)$\downarrow$ & Surf. (mm)$\downarrow$ & Cross. (pp)$\downarrow$ & V-F1 (pp)$\uparrow$\\
\midrule
Bottle and bowl & $+0.17$ & $-3.70$ & $-39.15$ & $-2.87$ \\
Box and can & $+14.25$ & $+23.97$ & $0.00$ & $-0.62$ \\
Desk & $+1.60$ & $+0.11$ & $0.00$ & $+9.86$ \\
Can, plate and turner & $+1.67$ & $+1.61$ & $-5.69$ & $-6.15$ \\
\bottomrule
\end{tabular*}
\par\smallskip
The added resources reduced the number of clips with intersections from two to zero. MPJPE rose on all four and only the desk gained vertex F1 (pp denotes percentage points). This trade-off without hand priority illustrates why we check hand fidelity alongside contact geometry (Sec.~3.2). All ten edits passed in both conditions. In each, three clips passed replay and a video check of the prespecified actions.

\subhead{Three rooms, three ways to handle a capsule}
\includegraphics[width=\linewidth]{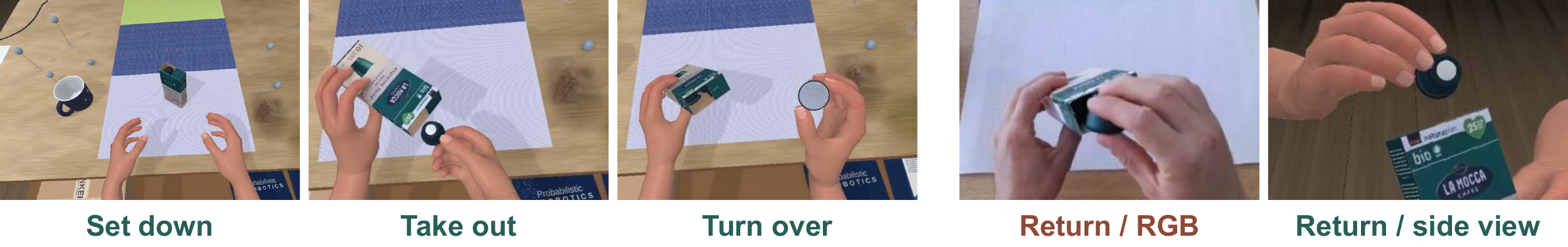}

\lead{Figure S2.}The first H2O sequence. The three views on the left follow the carton and capsule. On the right, the recording and rendered side view show the same instant.

Without hand priority, we replayed both hands throughout all three recordings (746, 548 and 498 frames). The last two feature the same person. In the first, the agent revised the hand poses and capsule path while keeping the camera and carton tracks fixed. The gap to the opening plane at the instant shown fell from 30 to 17\,mm. The video alone leaves the insertion time uncertain.

Blender flagged right-hand--capsule overlaps, including tangencies, in 177, 177 and 164 draft frames and none in the final scenes. Full release remains ambiguous in the third video.
\clearpage
\pagehead{From two object tracks to coordinated motion}
Separate cup and pitcher paths guide the arms. We evaluate the simulated execution in Fig.~6 by measuring where the spout lies relative to the moving opening of the cup.

{\centering
\begin{tikzpicture}[x=35pt,y=1pt,font=\sffamily\small,text=ink]
\fill[pine!9] (10.47,2) rectangle (11.85,22);
\draw[black!40,thin] (0,10) -- (12.4,10);
\draw[pine,line width=2pt] (10.47,10)--(11.85,10);
\foreach \m in {0,7.39,7.68,10.47,11.85,12.4}{\fill[pine] (\m,10) circle (1.9pt);}
\draw[ink!55] (7.39,13)--(7.39,27)--(6.94,27);
\draw[ink!55] (7.68,7)--(7.68,-8)--(7.23,-8);
\node[anchor=east] at (6.94,27) {Both pads contact handle \textbf{7.39\,s}};
\node[anchor=east] at (7.23,-8) {Pitcher leaves table \textbf{7.68\,s}};
\node[anchor=west] at (-.1,-8) {0\,s};
\node[anchor=east] at (12.5,-8) {12.4\,s};
\node[anchor=east,pine] at (12.5,31) {Final tilt \textbf{10.47--11.85\,s}};
\end{tikzpicture}\par}
\lead{Figure S3.}Events in the rollout shown in Fig.~6. Both gripper pads reach the handle 0.29\,s before the pitcher loses table support. The green interval marks the final tilt measured in Fig.~S4.

\subhead{Bringing the handle within reach}
We mounted two Panda arms on a simulated four-wheel base. One carries a 16-joint Allegro hand. The other starts with its gripper open, with the handle 1.41\,m from its shoulder. An upper bound on the shoulder-to-pad distance, obtained by summing link lengths, is 1.11\,m. Wheel torques drive the base 1.24\,m to the table. Both gripper pads contact the handle at 7.39\,s. The pitcher loses table support at 7.68\,s and rises 471\,mm.

\subhead{Using the cup as the reference}
We retimed both paths and solved for joint targets by inverse kinematics. In a stationary trial the vessels collided and only one fingertip stayed in contact with the cup at one instant. We gradually raised the pitcher target by 35\,mm in the controller. In the mobile run, all four pads stayed on the cup after the first 0.15\,s.

Let $x$ and $c$ be the world positions of the spout tip and cup opening center. Let $n$ be the rim plane's unit normal and $u$ the world up unit vector. With $n^\top u\ne0$, the projection of $x$ along gravity onto the rim plane is $x-hu$. Its vertical separation $h$ from the tip and radial offset $r$ from the opening center are
\[
 h=\frac{n^\top(x-c)}{n^\top u},\qquad r=\|x-hu-c\|_2 .
\]
{\centering

\begin{tikzpicture}[x=1pt,y=1pt,font=\sffamily\small,text=ink]
\fill[pine!8] (0,0) rectangle (414.95,28.56);
\draw[ink!50,thin] (0,60)--(0,0)--(414.95,0);
\foreach \y in {0,42,84} {
 \node[anchor=east] at (-1,\y*.68) {\y};
}
\node[anchor=west] at (32,56) {Spout offset $r$ (mm)};
\draw[pine,densely dashed] (0,28.56)--(414.95,28.56);
\node[anchor=south east,text=pine] at (414.95,29) {Opening radius};
\draw[ink,line join=round,line cap=round,line width=1.15pt] plot coordinates {(0.000,56.656) (1.930,54.998) (3.860,53.329) (5.790,51.652) (7.720,49.959) (9.650,48.233) (11.580,46.458) (13.510,44.621) (15.440,42.731) (17.370,40.806) (19.300,38.864) (21.230,36.921) (23.160,34.993) (25.090,33.092) (27.020,31.230) (28.950,29.418) (30.880,27.655) (32.810,25.939) (34.740,24.269) (36.670,22.650) (38.600,21.092) (40.530,19.591) (42.460,18.138) (44.390,16.714) (46.320,15.304) (48.250,13.914) (50.180,12.561) (52.110,11.272) (54.040,10.086) (55.970,9.040) (57.900,8.165) (59.830,7.492) (61.760,7.034) (63.690,6.796) (65.620,6.769) (67.550,6.925) (69.480,7.228) (71.410,7.641) (73.340,8.134) (75.270,8.683) (77.200,9.269) (79.130,9.869) (81.060,10.468) (82.990,11.048) (84.920,11.596) (86.850,12.100) (88.780,12.549) (90.710,12.940) (92.640,13.283) (94.570,13.588) (96.500,13.868) (98.430,14.131) (100.360,14.367) (102.290,14.564) (104.220,14.710) (106.150,14.797) (108.080,14.828) (110.010,14.808) (111.940,14.746) (113.870,14.647) (115.800,14.524) (117.730,14.388) (119.660,14.252) (121.590,14.128) (123.520,14.017) (125.450,13.912) (127.380,13.807) (129.310,13.698) (131.240,13.592) (133.170,13.497) (135.100,13.423) (137.030,13.376) (138.960,13.356) (140.890,13.357) (142.820,13.378) (144.750,13.415) (146.680,13.470) (148.610,13.543) (150.540,13.634) (152.470,13.738) (154.400,13.841) (156.330,13.928) (158.260,13.984) (160.190,14.003) (162.120,13.995) (164.050,13.975) (165.980,13.954) (167.910,13.939) (169.840,13.928) (171.770,13.917) (173.700,13.906) (175.630,13.895) (177.560,13.889) (179.490,13.892) (181.420,13.906) (183.350,13.936) (185.280,13.981) (187.210,14.039) (189.140,14.108) (191.070,14.185) (193.000,14.264) (194.930,14.341) (196.860,14.416) (198.790,14.487) (200.720,14.555) (202.650,14.622) (204.580,14.692) (206.510,14.765) (208.440,14.831) (210.370,14.875) (212.300,14.886) (214.230,14.854) (216.160,14.787) (218.090,14.695) (220.020,14.587) (221.950,14.469) (223.880,14.341) (225.810,14.199) (227.740,14.039) (229.670,13.863) (231.600,13.676) (233.530,13.486) (235.460,13.299) (237.390,13.120) (239.320,12.945) (241.250,12.775) (243.180,12.610) (245.110,12.450) (247.040,12.298) (248.970,12.154) (250.900,12.015) (252.830,11.878) (254.760,11.739) (256.690,11.595) (258.620,11.446) (260.550,11.292) (262.480,11.137) (264.410,10.985) (266.340,10.844) (268.270,10.719) (270.200,10.613) (272.130,10.524) (274.060,10.448) (275.990,10.382) (277.920,10.324) (279.850,10.272) (281.780,10.225) (283.710,10.183) (285.640,10.147) (287.570,10.117) (289.500,10.094) (291.430,10.078) (293.360,10.069) (295.290,10.063) (297.220,10.060) (299.150,10.056) (301.080,10.051) (303.010,10.044) (304.940,10.036) (306.870,10.027) (308.800,10.016) (310.730,10.004) (312.660,9.991) (314.590,9.977) (316.520,9.961) (318.450,9.942) (320.380,9.920) (322.310,9.893) (324.240,9.861) (326.170,9.826) (328.100,9.787) (330.030,9.744) (331.960,9.697) (333.890,9.648) (335.820,9.597) (337.750,9.545) (339.680,9.494) (341.610,9.442) (343.540,9.390) (345.470,9.339) (347.400,9.290) (349.330,9.243) (351.260,9.199) (353.190,9.158) (355.120,9.120) (357.050,9.083) (358.980,9.049) (360.910,9.015) (362.840,8.983) (364.770,8.952) (366.700,8.922) (368.630,8.893) (370.560,8.865) (372.490,8.839) (374.420,8.814) (376.350,8.791) (378.280,8.768) (380.210,8.747) (382.140,8.727) (384.070,8.708) (386.000,8.691) (387.930,8.674) (389.860,8.659) (391.790,8.645) (393.720,8.633) (395.650,8.621) (397.580,8.611) (399.510,8.603) (401.440,8.595) (403.370,8.588) (405.300,8.583) (407.230,8.579) (409.160,8.576) (411.090,8.575) (413.020,8.575) (414.950,8.576)};
\draw[ink!45] (147.838,0)--(147.838,60);
\draw[ink!45] (414.95,0)--(414.95,60);
\node at (280,55){Final tilt};
\foreach \x/\lab in {0/9.70,147.838/10.47,414.95/11.85} {
 \draw[ink!50] (\x,0)--(\x,-3);
 \node[anchor=north] at (\x,-3){\lab};
}
\node[anchor=north] at (280,-3){Simulation time (s)};
\end{tikzpicture}\par}
\lead{Figure S4.}The vertical projection of the spout moves inside the rim before the final tilt. The shaded band marks offsets within the rim. The trace shows every twentieth state. We measured the range on all 2,769 states in the final interval.

During the final tilt, $r$ ranged from 12.6 to 21.9\,mm, inside the estimated 42\,mm opening radius. The spout stayed 43.6--53.0\,mm above the rim plane along the vertical. The pitcher ended at $73.4^\circ$ from upright. This tests alignment without simulating liquid.

\subhead{Which quantities come from the episode?}
The programmed examples use geometry and retimed paths from the HOT3D runs without hand priority. We supplied the grasps, controllers, friction and simplified collision shapes. We assumed masses of 76\,g for the mouse, 93\,g for the capped bottle, 118\,g for the cup and 162\,g for the pitcher. Some surrounding objects serve only as visual context. After initialization, the simulator advances all manipulated objects as free bodies at 0.5\,ms steps. Only the robots receive commands.

The mouse rose 63\,mm and moved 457\,mm, ending within 1\,mm of its target. A six-axis virtual wrist tilted a bottle held by an Allegro hand, reducing the horizontal cap-to-bowl offset from 58 to 23\,mm.

\lead{Example sources.}Figs.~4--6, the H2O sequences, and the four tasks in Table~S3 use reconstructions without hand priority. The pen holder in Table~S4 uses hand priority. The spatula carry is a development example.
\clearpage
\pagehead{Learning robot skills from object motion}
\subhead{From a tool path to a loaded carry}
We retime the 0.97\,s carry in Fig.~1 to 2\,s with brief holds. The spatula and can are free bodies of 55 and 180\,g. Training uses the reference path and four endpoint shifts of $(\pm35,\pm35)$\,mm. Each policy uses arm or wrist coordinates and 41 goal-modulated Gaussian time features. At test offsets of $(\pm20,\pm20)$\,mm, endpoint errors are 11.6--12.0\,mm for the Panda and below 0.7\,mm for the virtual wrist, which bypasses arm kinematics.

\subhead{Varying the task layout}
For each of four HOT3D episodes reconstructed without hand priority, we choose a grasp, retime the object path and solve inverse kinematics for a fixed-base Panda. We generate one nominal demonstration and 48 variations. We vary the bowl position for the bottle, the target pose for the box, the initial pose and goal for the tumbler, and the bowl and ball positions for the paddle. Only the tumbler task starts with an open gripper.

\lead{Table S3.}Successes on 100 held-out configurations per task. The two replay methods use the nominal demonstration or the closest of 49 in normalized task coordinates. Both regressors use all 49 demonstrations.
\par\smallskip
{\small\sffamily
\begin{tabular*}{\linewidth}{@{\extracolsep{\fill}}lrrrr@{}}
\toprule
Task & Nominal replay & Nearest replay & Initial-state regression & Behavior cloning\\
\midrule
Tilt a capped bottle & 10 & 94 & 100 & 100\\
Place a box & 5 & 58 & 100 & 100\\
Lift a tumbler & 0 & 25 & 100 & 100\\
Sweep a ball & 11 & 95 & 100 & 100\\
\bottomrule
\end{tabular*}}
\par\smallskip
Initial-state regression predicts all commands from the starting conditions and goal. Behavior cloning uses simulated robot and object states and task parameters to predict joint and gripper targets with a ridge regressor at each 20\,ms step.

We require both pads to maintain contact for at least 98\% of transport and reject unintended contacts and control limit violations. The bottle must tilt past $125^\circ$ with its cap within 20\,mm of the bowl center horizontally. The box must settle within 20\,mm and $10^\circ$ of the target after release. We lower the paddle path by up to 39\,mm. The paddle must sweep over 1.6 turns with at most 20\,mm RMS path error and push a ball over 25\,mm inside the bowl.

\subhead{Training on the shape of a pen holder and the motion of a tumbler}
We remove the pens from the holder reconstructed with hand priority and align its axes with the tumbler's (HOT3D object 1 in both videos). Each starting pose yields 11 silhouettes at azimuths spanning $\pm35^\circ$. Flattening along the central camera rays to the vessel's center depth preserves that view. We pair each set of 539 silhouettes with the same 49 lift trajectories.

\lead{Table S4.}Each pair uses the same lift demonstrations and views. We evaluate all three training draws on the same 100 layouts. Medians include failures. See the \href{https://bear-ty.github.io/ActMirror_page/\#tumbler-lift}{\textcolor{pine}{project page}} for an additional shape control.
\par\smallskip
{\small\sffamily
\begin{tabular*}{\linewidth}{@{\extracolsep{\fill}}lrrrrrr@{}}
\toprule
& \multicolumn{3}{c}{Successes out of 100} & \multicolumn{3}{c}{Median position error (mm)}\\
\cmidrule(lr){2-4}\cmidrule(l){5-7}
Training geometry & Draw 1 & Draw 2 & Draw 3 & Draw 1 & Draw 2 & Draw 3\\
\midrule
Flattened shell & 90 & 87 & 89 & 7.10 & 8.79 & 6.34\\
Reconstructed shell & 100 & 99 & 100 & 5.09 & 5.99 & 4.69\\
\bottomrule
\end{tabular*}}
\par\smallskip
From the silhouette centroid, normalized Fourier contour descriptors, camera azimuth and goal, quadratic ridge regression predicts 241 sets of joint and gripper targets. We extract the test silhouette by color from one initial RGB image. A convex hull of the reference vessel supplies both visual and collision geometry. We vary azimuth by $\pm35^\circ$, yaw by $\pm17^\circ$, start by $\pm(28,48)$\,mm and goal by $\pm(62,53)$\,mm. We exclude three initial overlaps before execution and take the first 100 valid layouts.

Success requires a lift over 160\,mm, no table contact after 2.5\,s and a final grasp within 20\,mm and $15^\circ$ of the target pose. With flattened training geometry, the arm still lifts and holds the vessel in 97--98 trials per draw. The larger gap is in reaching the target pose.

\clearpage
\pagehead{How the agent weighs hand and object evidence}
We translate the hand-priority instruction from Chinese.

\begin{quote}\itshape
Prioritize hand fidelity. From the first scene estimate, preserve credible wrist positions, palm orientations and local finger poses for each hand separately. If they conflict with the scene, first check the camera, object geometry, poses and support. Retain clear object evidence. When occlusion, tracking failure or a clear error supported by video and geometry warrants a correction, adjust the affected interval or discard the initial estimate. Avoid severe penetration, floating objects, incorrect support and abrupt, unnatural motion. Keep the initial estimates for comparison.
\end{quote}

\subhead{Study design and clip groups}
After reviewing scores without hand priority, we piloted hand priority on the bottle, box and desk, then examined the tumbler handoff for sustained FAH-L depth error. We used fixed wording for the six subsequent clips. Each agent started afresh without access to earlier solutions or scores.

\lead{Table S5.}Clip means under the two instructions. Distances are in mm, PCK and V-F1 in percent (Sec.~4.2).
\par\smallskip
\begingroup\small
\begin{tabular*}{\linewidth}{@{\extracolsep{\fill}}llrrrrrrr@{}}
\toprule
& & Draft & \multicolumn{6}{c}{Final scene}\\
\cmidrule(lr){3-3}\cmidrule(l){4-9}
Clips & Guidance & MPJPE & MPJPE & Rel. & PCK & Surf. & W-Surf. & V-F1\\
\midrule
Pilot (3) & w/o hand priority & 24.96 & 26.54 & 12.99 & 90.19 & 19.75 & 18.53 & 46.66 \\
 & ActMirror & 19.38 & 19.05 & 9.09 & 96.97 & 12.42 & 12.27 & 46.15 \\
\addlinespace[3pt]
Tumbler (1) & w/o hand priority & 23.19 & 21.49 & 12.31 & 98.84 & 11.50 & 8.79 & 46.49 \\
 & ActMirror & 15.64 & 15.90 & 11.46 & 99.50 & 8.03 & 7.27 & 46.55 \\
\addlinespace[3pt]
Subsequent (6) & w/o hand priority & 27.52 & 28.22 & 22.51 & 85.83 & 15.58 & 21.54 & 49.32 \\
 & ActMirror & 17.56 & 18.28 & 12.51 & 98.32 & 14.37 & 15.54 & 50.41 \\
\addlinespace[3pt]
All clips (10) & w/o hand priority & 26.32 & 27.04 & 18.63 & 88.44 & 16.42 & 19.37 & 48.24 \\
 & ActMirror & 17.91 & 18.27 & 11.38 & 98.03 & 13.15 & 13.73 & 48.75 \\
\bottomrule
\end{tabular*}
\endgroup\par\smallskip
On the six subsequent clips, hand priority improved MPJPE on four and wrist-relative joint error on all six. Two clips, the cup with a weight and the utensil change, account for 82.5\% of the net MPJPE reduction in this group. Table~S6 gives the individual results.

\lead{Without hand priority.}Crossings fell from 1,137 to zero in 5,037 pairs (29.57\% to 0\% by clip), while vertex F1 fell from 48.69\% to 48.24\%.

\subhead{Absolute position and local pose}
Standard FAH-L includes a fingertip correction that the agent's MANO initialization omits. On the 2,510 hand frames with replayable initial parameters, mean MPJPE was 21.38\,mm for standard FAH-L and 21.34\,mm for the initialization. The final scenes without hand priority gave 27.07\,mm. With hand priority, the draft gave 17.92\,mm and the final scene 18.28\,mm. 

\lead{Large errors.}We also counted hand frames whose mean error over 21 joints exceeded a threshold. PCK applies the threshold to individual joints. At 50\,mm, the counts were 229 without hand priority, 112 for FAH-L and 42 with hand priority. At 100\,mm they were 17, 17 and zero. Wrist errors above 50\,mm occurred 484, 152 and 76 times. These counts pool frames across clips.

\lead{Revision.}With hand priority, the number of vertex matches fell from 76,980 to 73,654 out of 163,423 reference positives. Predicted positives fell from 117,213 to 110,501. On the desk, the hand followed the cup through the pull, but vertex F1 for the cup fell from 60.41\% to 44.48\%.

\subhead{Time and model usage}
Time to final submission averaged 64.88 minutes without hand priority and 63.09 minutes with hand priority over ten completed runs each (one interrupted session was repeated). Mean uncached input plus output tokens rose from 396,183 to 455,680.

For Table~S2, runs with and without the additional resources averaged 62.01 and 66.85 minutes and 396,502 and 381,348 uncached input plus output tokens.
\clearpage
\pagehead{Per-clip results and error analysis}
\lead{Table S6.}Final scenes under hand priority. The first five measures are distances in mm. View, C-IoU and V-F1 are percentages. Edits count independently verified objects. All scenes cleared the triangle intersection test at the recorded instants.

\begingroup\small
\setlength{\tabcolsep}{3.4pt}
\renewcommand{\arraystretch}{1.14}
\begin{tabular*}{\linewidth}{@{\extracolsep{\fill}}lrrrrrrrrr@{}}
\toprule
Objects & Wrist & MPJPE & Rel. & Surf. & W-Surf. & View & C-IoU & V-F1 & Edits\\
\midrule
Carafe & 8.29 & 10.41 & 8.30 & 8.78 & 8.71 & 88.71 & 100.00 & 48.87 & 1/1 \\
Bottle, bowl & 17.42 & 19.07 & 7.20 & 15.51 & 12.32 & 84.72 & 99.49 & 64.39 & 2/2 \\
Cup, weight & 30.55 & 18.92 & 21.15 & 3.51 & 14.16 & 78.10 & 98.95 & 58.03 & 2/2 \\
Box, can & 12.80 & 17.43 & 9.89 & 16.64 & 14.85 & 81.26 & 49.27 & 30.60 & 2/2 \\
Desk objects & 19.77 & 20.64 & 10.17 & 5.11 & 9.65 & 84.12 & 96.50 & 43.46 & 3/3 \\
Wooden spatula & 22.85 & 23.86 & 9.95 & 26.44 & 21.33 & 71.26 & 95.54 & 52.66 & 1/1 \\
Can, plate, turner & 20.36 & 17.91 & 9.46 & 8.45 & 11.52 & 75.03 & 93.17 & 57.30 & 3/3 \\
Tumbler & 13.70 & 15.90 & 11.46 & 8.03 & 7.27 & 82.46 & 93.79 & 46.55 & 1/1 \\
Two tools, bowl & 22.59 & 18.74 & 15.05 & 20.89 & 23.21 & 68.34 & 100.00 & 45.82 & 3/3 \\
Pitcher, mug & 19.76 & 19.84 & 11.15 & 18.15 & 14.34 & 70.89 & 96.72 & 39.80 & 2/2 \\
\bottomrule
\end{tabular*}
\endgroup\par\smallskip
\subhead{What changes with the viewpoint?}
We project each mesh into the two withheld Aria cameras. For each object and camera, we sum the pixel intersections and unions with HOT3D amodal masks over 30 instants (frames 3, 8, \ldots, 148) and divide the totals. We average over cameras, objects within clips and clips. The planar control moves each vertex along its input ray to the object's median vertex depth in that frame. At the wider camera baseline, the mesh scores 75.24\% versus 65.67\% for the plane.

\subhead{Which objects account for the improvement?}
The cup and weight in one clip and the box and can in another contributed most of the surface gain. Across the other eight clips, mean error changed from 13.47 to 13.92\,mm.
 
\subhead{How do contact timing and area differ?}
For each object, C-IoU divides the number of hand frames marked in both tracks by the number marked in either. We omit two bowls and a plate with empty unions. In one clip the box scored 98.54\%. The can had one predicted hand frame in contact and none in the reference, giving it zero and the clip 49.27\%. V-F1 counts matching vertices twice and divides by the total number marked across both tracks. The two scores therefore distinguish timing from the location of contact on the hand.

\subhead{Where does the depth information come from?}
During the tumbler handoff, the right wrist lay near its observed image location for 48 frames. FAH-L and ActMirror gave median projection errors of 2.36 and 2.43 pixels, yet their mean signed depth errors were $-54.79$ and $-8.65$\,mm. The agent used the rim and opposing fingers to constrain the grasp. MPJPE was 53.35\,mm for FAH-L, 20.44\,mm without hand priority and 19.39\,mm with hand priority. Both runs corrected much of the depth error.

In the utensil clip, the left hand stayed near the table. Without hand priority, its wrist error exceeded 50\,mm in all 140 eligible frames. With hand priority it stayed within 50\,mm in every one. Mean wrist error fell from 80.76 to 20.05\,mm and palm error from $75.36^\circ$ to $8.94^\circ$. The right hand switched tools during this interval.

\subhead{What do editing and replay test?}
Editing tests whether a change affects the intended assembly. All 20 objects passed in each condition, with tracks covering all 3,000 object frames. Replay also requires the animation and saved tracks to agree in time. Nine of ten scenes passed in each condition. We included the clip that exceeded the 2\,ms tolerance in both accuracy and editing results.

\subhead{What can be read without a solver?}
The task record gives a title, description, time intervals and the objects involved in each interaction. A separate reader can identify the hand holding a tool and follow the load while the grasp changes. The saved surface pairs identify the hand vertices and object parts used to check each interaction. Suggested asset properties, when requested, give a user a starting point for modeling cavities, support surfaces or joint limits. We configured collision proxies and material parameters separately for simulation.

\clearpage
\pagehead{Camera-space hands and wrist depth}
\subhead{How were the hand methods compared?}
We evaluated the same 1,500 rectified RGB frames from ten HOT3D clips. WiLoR and HaWoR use the full WiLoR detector at 640 pixels, with confidence threshold 0.30 and class-aware suppression at 0.70 intersection over union. We retain the highest-scoring detection for each predicted side. We use no reference boxes, side reassignment, imputation across missed detections or rescaling to reference poses.

\lead{Calibration.}For $768\times768$ input the focal length is 360 pixels on each axis and the principal point is $p=(383.5,383.5)$ pixels. WiLoR uses the full model and a crop expansion of 2. Its internal focal length stays fixed. For square crop width $b$ in pixels, crop center $u$, weak-perspective scale $s$, focal length $f$ and predicted lateral translation $d$, we recover camera translation as $(d+2(u-p)/(bs),\,2f/(bs))$. Local hand shape and metric scale are unchanged.

\lead{Temporal model.}We run HaWoR's camera-space stage on contiguous detections per side in 16-frame chunks, trimming end padding. We use the original box center after left-hand reflection to account for a one-pixel convention difference. World tracking and infilling are outside this comparison. Both models use the same licensed MANO assets. We regress 21 joints from 778 vertices with a common regressor per side. The palm normal is the normalized cross product of vectors from the wrist to joints 1 and 7 in this ordering. PA alignment excludes reflections.

\lead{Coverage.}EgoHSI3R detected 2,459 of 2,516 eligible hand frames. WiLoR and HaWoR detected the same 2,418. FAH-L and both harness conditions covered all 2,516. Table~2 weights clips equally. On the 2,417 hand frames shared by all methods, clip-mean MPJPE in Table~2 order was 49.39, 51.58, 19.62, 20.95 and 18.41\,mm. The ablation gave 27.46\,mm.

\subhead{Which errors were corrected and which were introduced?}
We paired final predictions to standard FAH-L by video, hand and recorded instant. This post hoc comparison uses the optical axis in the current camera frame. Of 112 hand frames with FAH-L MPJPE above 50\,mm, all had wrist position error above 50\,mm and 87 had absolute wrist depth error above 50\,mm. Selecting on depth alone gives 99 hand frames.

\lead{Recovery.}Of those 99, both guidance conditions corrected the same 83. Four more were corrected only without hand priority and five only with hand priority. Seven remained above threshold in both. On the 99 frames, mean absolute depth error was 70.07\,mm for FAH-L, 23.12\,mm without hand priority and 23.78\,mm with hand priority. Corresponding MPJPE was 82.37, 29.51 and 30.58\,mm.

\lead{Preservation.}The remaining 2,417 hand frames were within 50\,mm for FAH-L. This set shares 2,333 members with the common-detection set above. Drafts without and with hand priority introduced 193 and seven outliers, respectively. The final scenes introduced 304 and five. With the replayable MANO initialization as reference on 2,510 valid hand frames, the two final sets corrected 86 and 87 of 98 outliers and introduced 304 and five.

\lead{Sensitivity.}On the six subsequent clips, hand priority corrected 29 of 36 and introduced three. Two clips accounted for 233 of the 304 new outliers without hand priority. Across all ten clips, changing the cutoff to 40\,mm gave 440 versus 28 new outliers, and 60\,mm gave 152 versus zero. These counts measure how many hand frames were affected. A sustained error can span many frames.

\subhead{Acknowledgments and image credits}
{\small We thank the authors of \href{https://github.com/noahcao/FAH}{FAH} and credit Ultralytics YOLOv8 for the detector lineage. Through FAH-L we used Meta's SAM 3D Body and DINOv3. We also used \href{https://mano.is.tue.mpg.de/}{MANO} (Romero et al.), Blender and MuJoCo, with Panda and Allegro models from MuJoCo Menagerie. The \href{https://github.com/noahcao/FAH/blob/main/WEIGHTS_LICENSE}{FAH weights license} accompanies the source files.

We thank the creators of \href{https://facebookresearch.github.io/hot3d/}{HOT3D} (Banerjee et al.), \href{https://taeinkwon.com/projects/h2o/}{H2O} (Kwon et al.) and \href{https://arctic.is.tue.mpg.de/}{ARCTIC} (Fan et al.). The banner in Fig.~1 includes H2O and ARCTIC examples. Fig.~S2 pairs H2O crops with renderings. We rectified, cropped and annotated HOT3D images from Meta Platforms Technologies, LLC. The sequence images and adaptations of them retain \href{https://creativecommons.org/licenses/by-sa/4.0/}{CC BY-SA 4.0}. Hand annotations used for evaluation carry \href{https://creativecommons.org/licenses/by-nc-sa/4.0/}{CC BY-NC-SA 4.0}.\par}

{\small
\begin{thebibliography}{40}
\providecommand{\natexlab}[1]{#1}
\providecommand{\url}[1]{\texttt{#1}}
\expandafter\ifx\csname urlstyle\endcsname\relax
  \providecommand{\doi}[1]{doi: #1}\else
  \providecommand{\doi}{doi: \begingroup \urlstyle{rm}\Url}\fi

\bibitem[Banerjee et~al.(2025)Banerjee, Shkodrani, Moulon, Hampali, Han, Zhang,
  Zhang, Fountain, Miller, Basol, Newcombe, Wang, Engel, and
  Hodan]{banerjee2025hot}
Prithviraj Banerjee, Sindi Shkodrani, Pierre Moulon, Shreyas Hampali, Shangchen
  Han, Fan Zhang, Linguang Zhang, Jade Fountain, Edward Miller, Selen Basol,
  Richard Newcombe, Robert Wang, Jakob~Julian Engel, and Tomas Hodan.
\newblock {HOT3D}: Hand and object tracking in {3D} from egocentric multi-view
  videos.
\newblock In \emph{Proc. IEEE/CVF Conf. on Computer Vision and Pattern
  Recognition (CVPR)}, pages 7061--7071, 2025.

\bibitem[Brahmbhatt et~al.(2020)Brahmbhatt, Tang, Twigg, Kemp, and Hays]{cp}
Samarth Brahmbhatt, Chengcheng Tang, Christopher~D. Twigg, Charles~C. Kemp, and
  James Hays.
\newblock {ContactPose}: A dataset of grasps with object contact and hand pose.
\newblock In \emph{Proc. European Conf. on Computer Vision (ECCV)}, pages
  361--378, 2020.

\bibitem[Cao(2026)]{cao2026fah}
Jinkun Cao.
\newblock Fast and accurate hand estimation in pixels, interaction and world
  space.
\newblock \emph{arXiv preprint arXiv:2611.07711v1}, 2026.

\bibitem[Chao et~al.(2021)Chao, Yang, Xiang, Molchanov, Handa, Tremblay,
  Narang, Wyk, Iqbal, Birchfield, Kautz, and Fox]{dexycb}
Yu-Wei Chao, Wei Yang, Yu Xiang, Pavlo Molchanov, Ankur Handa, Jonathan
  Tremblay, Yashraj~S. Narang, Karl~Van Wyk, Umar Iqbal, Stan Birchfield, Jan
  Kautz, and Dieter Fox.
\newblock {DexYCB}: A benchmark for capturing hand grasping of objects.
\newblock In \emph{Proc. IEEE/CVF Conf. on Computer Vision and Pattern
  Recognition (CVPR)}, pages 9040--9049, 2021.

\bibitem[Dong et~al.(2026)Dong, Ding, Yao, Yang, Yi, and Xu]{dong2026hoiworld}
Shaocong Dong, Lihe Ding, Feiyu Yao, Chenxiao Yang, Li Yi, and Dan Xu.
\newblock {HOI-World}: Joint video and {4D} geometry generation for hand-object
  interaction.
\newblock \emph{arXiv preprint arXiv:2612.40471v1}, 2026.

\bibitem[Fan et~al.(2023)Fan, Taheri, Tzionas, Kocabas, Kaufmann, Black, and
  Hilliges]{fan2023arctic}
Zicong Fan, Omid Taheri, Dimitrios Tzionas, Muhammed Kocabas, Manuel Kaufmann,
  Michael~J. Black, and Otmar Hilliges.
\newblock {ARCTIC}: A dataset for dexterous bimanual hand-object manipulation.
\newblock In \emph{Proc. IEEE/CVF Conf. on Computer Vision and Pattern
  Recognition (CVPR)}, pages 12943--12954, 2023.

\bibitem[Fan et~al.(2024)Fan, Parelli, Kadoglou, Chen, Kocabas, Black, and
  Hilliges]{fan2024hold}
Zicong Fan, Maria Parelli, Maria~Eleni Kadoglou, Xu Chen, Muhammed Kocabas,
  Michael~J. Black, and Otmar Hilliges.
\newblock {HOLD}: Category-agnostic {3D} reconstruction of interacting hands
  and objects from video.
\newblock In \emph{Proc. IEEE/CVF Conf. on Computer Vision and Pattern
  Recognition (CVPR)}, pages 494--504, 2024.

\bibitem[Fang et~al.(2026)Fang, Zheng, Zhu, Fang, and Long]{fang2026hoi}
Dinglong Fang, Jingcheng Zheng, Hao Zhu, Jiemin Fang, and Xiao-Xiao Long.
\newblock {HOI-GPT}: Agentic {4D} hand-object reconstruction.
\newblock \emph{arXiv preprint arXiv:2612.11062v2}, 2026.

\bibitem[Grady et~al.(2021)Grady, Tang, Twigg, Vo, Brahmbhatt, and Kemp]{opt}
Patrick Grady, Chengcheng Tang, Christopher~D. Twigg, Minh Vo, Samarth
  Brahmbhatt, and Charles~C. Kemp.
\newblock {ContactOpt}: Optimizing contact to improve grasps.
\newblock In \emph{Proc. IEEE/CVF Conf. on Computer Vision and Pattern
  Recognition (CVPR)}, pages 1471--1481, 2021.

\bibitem[Hampali et~al.(2020)Hampali, Rad, Oberweger, and Lepetit]{honn}
Shreyas Hampali, Mahdi Rad, Markus Oberweger, and Vincent Lepetit.
\newblock {HOnnotate}: A method for {3D} annotation of hand and object poses.
\newblock In \emph{Proc. IEEE/CVF Conf. on Computer Vision and Pattern
  Recognition (CVPR)}, pages 3193--3203, 2020.

\bibitem[He et~al.(2025)He, Liu, Liu, and Yi]{he2025sync}
Wenkun He, Yun Liu, Ruitao Liu, and Li Yi.
\newblock {SyncDiff}: Synchronized motion diffusion for multi-body human-object
  interaction synthesis.
\newblock In \emph{Proc. IEEE/CVF Int. Conf. on Computer Vision (ICCV)}, pages 11731--11743, 2025.

\bibitem[Huang et~al.(2023)Huang, Wang, Zhang, Li, Wu, and
  Fei-Fei]{huang2023voxposer}
Wenlong Huang, Chen Wang, Ruohan Zhang, Yunzhu Li, Jiajun Wu, and Li Fei-Fei.
\newblock {VoxPoser}: Composable {3D} value maps for robotic manipulation with
  language models.
\newblock In \emph{Proc. Conf. on Robot Learning (CoRL)}, pages 540--562, 2023.

\bibitem[Kwon et~al.(2021)Kwon, Tekin, St{\"u}hmer, Bogo, and
  Pollefeys]{kwon2021h2o}
Taein Kwon, Bugra Tekin, Jan St{\"u}hmer, Federica Bogo, and Marc Pollefeys.
\newblock {H2O}: Two hands manipulating objects for first person interaction
  recognition.
\newblock In \emph{Proc. IEEE/CVF Int. Conf. on Computer Vision (ICCV)}, pages
  10118--10128, 2021.

\bibitem[Le et~al.(2025)Le, Xie, Liang, Wang, Yang, Ma, Vedder, Krishna,
  Jayaraman, and Eaton]{art}
Long Le, Jason Xie, William Liang, Hung-Ju Wang, Yue Yang, Yecheng~Jason Ma,
  Kyle Vedder, Arjun Krishna, Dinesh Jayaraman, and Eric Eaton.
\newblock {Articulate-Anything}: Automatic modeling of articulated objects via
  a vision-language foundation model.
\newblock In \emph{International Conference on Learning Representations
  (ICLR)}, 2025.

\bibitem[Liang et~al.(2023)Liang, Huang, Xia, Xu, Hausman, Ichter, Florence,
  and Zeng]{cap}
Jacky Liang, Wenlong Huang, Fei Xia, Peng Xu, Karol Hausman, Brian Ichter, Pete
  Florence, and Andy Zeng.
\newblock Code as policies: Language model programs for embodied control.
\newblock In \emph{Proc. IEEE Int. Conf. on Robotics and Automation (ICRA)},
  pages 9493--9500, 2023.

\bibitem[Liu et~al.(2022)Liu, Liu, Jiang, Lyu, Wan, Shen, Liang, Fu, Wang, and
  Yi]{hoi4d}
Yunze Liu, Yun Liu, Che Jiang, Kangbo Lyu, Weikang Wan, Hao Shen, Boqiang
  Liang, Zhoujie Fu, He Wang, and Li Yi.
\newblock {HOI4D}: A {4D} egocentric dataset for category-level human-object
  interaction.
\newblock In \emph{Proc. IEEE/CVF Conf. on Computer Vision and Pattern
  Recognition (CVPR)}, pages 20981--20990, 2022.

\bibitem[Ma et~al.(2024)Ma, Liang, Wang, Huang, Bastani, Jayaraman, Zhu, Fan,
  and Anandkumar]{ma2024eureka}
Yecheng~Jason Ma, William Liang, Guanzhi Wang, De-An Huang, Osbert Bastani,
  Dinesh Jayaraman, Yuke Zhu, Jim Fan, and Anima Anandkumar.
\newblock {Eureka}: Human-level reward design via coding large language models.
\newblock In \emph{International Conference on Learning Representations
  (ICLR)}, 2024.

\bibitem[Mandlekar et~al.(2023)Mandlekar, Nasiriany, Wen, Akinola, Narang, Fan,
  Zhu, and Fox]{mimic}
Ajay Mandlekar, Soroush Nasiriany, Bowen Wen, Iretiayo Akinola, Yashraj Narang,
  Linxi Fan, Yuke Zhu, and Dieter Fox.
\newblock {MimicGen}: A data generation system for scalable robot learning
  using human demonstrations.
\newblock In \emph{Proc. Conf. on Robot Learning (CoRL)}, pages 1820--1864,
  2023.

\bibitem[Park et~al.(2026)Park, Chang, and Park]{park2026codehoi}
Seonghwan Park, Inho Chang, and Min-Gyu Park.
\newblock {CodeHOI}: Code with agents for physically plausible {4D} hand-object
  interaction.
\newblock \emph{arXiv preprint arXiv:2611.31976v1}, 2026.

\bibitem[Pavlakos et~al.(2024)Pavlakos, Shan, Radosavovic, Kanazawa, Fouhey,
  and Malik]{hamer}
Georgios Pavlakos, Dandan Shan, Ilija Radosavovic, Angjoo Kanazawa, David
  Fouhey, and Jitendra Malik.
\newblock Reconstructing hands in {3D} with transformers.
\newblock In \emph{Proc. IEEE/CVF Conf. on Computer Vision and Pattern
  Recognition (CVPR)}, pages 9826--9836, 2024.

\bibitem[Pei et~al.(2026)Pei, Ye, Chen, Cao, and Xu]{pei2026egohsi}
Mingzhi Pei, Zhangchen Ye, Ruoqu Chen, Liu Cao, and Mengdi Xu.
\newblock {EgoHSI3R}: Online {4D} hand-scene interaction reconstruction from
  egocentric video.
\newblock \emph{arXiv preprint arXiv:2610.40832v1}, 2026.

\bibitem[Potamias et~al.(2025)Potamias, Zhang, Deng, and
  Zafeiriou]{potamias2025wilor}
Rolandos~Alexandros Potamias, Jinglei Zhang, Jiankang Deng, and Stefanos
  Zafeiriou.
\newblock {WiLoR}: End-to-end {3D} hand localization and reconstruction
  in-the-wild.
\newblock In \emph{Proc. IEEE/CVF Conf. on Computer Vision and Pattern
  Recognition (CVPR)}, pages 12242--12254, 2025.

\bibitem[Qin et~al.(2022)Qin, Wu, Liu, Jiang, Yang, Fu, and Wang]{dexmv}
Yuzhe Qin, Yueh-Hua Wu, Shaowei Liu, Hanwen Jiang, Ruihan Yang, Yang Fu, and
  Xiaolong Wang.
\newblock {DexMV}: Imitation learning for dexterous manipulation from human
  videos.
\newblock In \emph{Proc. European Conf. on Computer Vision (ECCV)}, pages
  570--587, 2022.

\bibitem[Romero et~al.(2017)Romero, Tzionas, and Black]{romero2017mano}
Javier Romero, Dimitrios Tzionas, and Michael~J. Black.
\newblock Embodied hands: Modeling and capturing hands and bodies together.
\newblock \emph{ACM Transactions on Graphics}, 36\penalty0 (6):\penalty0
  245:1--245:17, 2017.

\bibitem[Shi et~al.(2026)Shi, Ye, Liu, Liu, Xu, He, Li, Chen, and
  Shen]{shi2026agile}
Jin-Chuan Shi, Binhong Ye, Tao Liu, Xiaoyang Liu, Yangjinhui Xu, Junzhe He,
  Zeju Li, Hao Chen, and Chunhua Shen.
\newblock {AGILE}: Hand-object interaction reconstruction from video via
  agentic generation.
\newblock In \emph{ACM SIGGRAPH Conference Papers}, pages 44:1--44:11, 2026.

\bibitem[Sur{\'i}s et~al.(2023)Sur{\'i}s, Menon, and Vondrick]{viper}
D{\'i}dac Sur{\'i}s, Sachit Menon, and Carl Vondrick.
\newblock {ViperGPT}: Visual inference via {Python} execution for reasoning.
\newblock In \emph{Proc. IEEE/CVF Int. Conf. on Computer Vision (ICCV)}, pages
  11854--11864, 2023.

\bibitem[Taheri et~al.(2020)Taheri, Ghorbani, Black, and Tzionas]{grab}
Omid Taheri, Nima Ghorbani, Michael~J. Black, and Dimitrios Tzionas.
\newblock {GRAB}: A dataset of whole-body human grasping of objects.
\newblock In \emph{Proc. European Conf. on Computer Vision (ECCV)}, pages
  581--600, 2020.

\bibitem[Todorov et~al.(2012)Todorov, Erez, and Tassa]{todorov2012mujoco}
Emanuel Todorov, Tom Erez, and Yuval Tassa.
\newblock {MuJoCo}: A physics engine for model-based control.
\newblock In \emph{IEEE/RSJ International Conference on Intelligent Robots and
  Systems (IROS)}, pages 5026--5033, 2012.

\bibitem[Wang et~al.(2024{\natexlab{a}})Wang, Shi, Wang, Zhang, Fei-Fei, and
  Liu]{dexcap}
Chen Wang, Haochen Shi, Weizhuo Wang, Ruohan Zhang, Li Fei-Fei, and Karen Liu.
\newblock {DexCap}: Scalable and portable mocap data collection system for
  dexterous manipulation.
\newblock In \emph{Robotics: Science and Systems (RSS)}, 2024{\natexlab{a}}.

\bibitem[Wang et~al.(2024{\natexlab{b}})Wang, Xie, Jiang, Mandlekar, Xiao, Zhu,
  Fan, and Anandkumar]{wang2024voyager}
Guanzhi Wang, Yuqi Xie, Yunfan Jiang, Ajay Mandlekar, Chaowei Xiao, Yuke Zhu,
  Linxi Fan, and Anima Anandkumar.
\newblock {Voyager}: An open-ended embodied agent with large language models.
\newblock \emph{Transactions on Machine Learning Research}, 2024{\natexlab{b}}.

\bibitem[Wang et~al.(2026)Wang, Zhang, Wang, Li, and Zuo]{wang2026arthoi}
Zikai Wang, Zhilu Zhang, Yiqing Wang, Hui Li, and Wangmeng Zuo.
\newblock {ArtHOI}: Taming foundation models for monocular {4D} reconstruction
  of hand-articulated-object interactions.
\newblock In \emph{Proc. IEEE/CVF Conf. on Computer Vision and Pattern
  Recognition (CVPR)}, pages 15925--15936, 2026.

\bibitem[Wen et~al.(2023)Wen, Tremblay, Blukis, Tyree, M{\"u}ller, Evans, Fox,
  Kautz, and Birchfield]{bundle}
Bowen Wen, Jonathan Tremblay, Valts Blukis, Stephen Tyree, Thomas M{\"u}ller,
  Alex Evans, Dieter Fox, Jan Kautz, and Stan Birchfield.
\newblock {BundleSDF}: Neural {6-DoF} tracking and {3D} reconstruction of
  unknown objects.
\newblock In \emph{Proc. IEEE/CVF Conf. on Computer Vision and Pattern
  Recognition (CVPR)}, pages 606--617, 2023.

\bibitem[Wen et~al.(2024)Wen, Yang, Kautz, and Birchfield]{found}
Bowen Wen, Wei Yang, Jan Kautz, and Stan Birchfield.
\newblock {FoundationPose}: Unified {6D} pose estimation and tracking of novel
  objects.
\newblock In \emph{Proc. IEEE/CVF Conf. on Computer Vision and Pattern
  Recognition (CVPR)}, pages 17868--17879, 2024.

\bibitem[Wu et~al.(2026)Wu, Yu, Tan, Li, Sun, Chen, Zuo, Cui, and
  Jia]{wu2026egohoir}
Junzhe Wu, Mingrui Yu, Tiao Tan, Zheng Li, Jiaqi Sun, Bokui Chen, Xingxing Zuo,
  Hanqing Cui, and Yufei Jia.
\newblock {EgoHOIR}: A benchmark for hand-object interaction recovery from
  egocentric video.
\newblock \emph{arXiv preprint arXiv:2612.20864v2}, 2026.

\bibitem[Yang et~al.(2024)Yang, Jimenez, Wettig, Lieret, Yao, Narasimhan, and
  Press]{yang2024swe}
John Yang, Carlos~E. Jimenez, Alexander Wettig, Kilian Lieret, Shunyu Yao,
  Karthik Narasimhan, and Ofir Press.
\newblock {SWE-agent}: Agent-computer interfaces enable automated software
  engineering.
\newblock In \emph{Advances in Neural Information Processing Systems}, pages
  50528--50652, 2024.

\bibitem[Yang et~al.(2021)Yang, Zhan, Li, Xu, Li, and Lu]{cpf}
Lixin Yang, Xinyu Zhan, Kailin Li, Wenqiang Xu, Jiefeng Li, and Cewu Lu.
\newblock {CPF}: Learning a contact potential field to model the hand-object
  interaction.
\newblock In \emph{Proc. IEEE/CVF Int. Conf. on Computer Vision (ICCV)}, pages
  11077--11086, 2021.

\bibitem[Yao et~al.(2023)Yao, Zhao, Yu, Du, Shafran, Narasimhan, and
  Cao]{react}
Shunyu Yao, Jeffrey Zhao, Dian Yu, Nan Du, Izhak Shafran, Karthik Narasimhan,
  and Yuan Cao.
\newblock {ReAct}: Synergizing reasoning and acting in language models.
\newblock In \emph{International Conference on Learning Representations
  (ICLR)}, 2023.

\bibitem[Ye et~al.(2026)Ye, Li, Rong, and Liu]{ye2026whole}
Yufei Ye, Jiaman Li, Ryan Rong, and C.~Karen Liu.
\newblock {WHOLE}: World-grounded hand-object lifted from egocentric videos.
\newblock In \emph{Proc. IEEE/CVF Conf. on Computer Vision and Pattern
  Recognition, Findings Track (CVPRF)}, pages 3481--3491, 2026.

\bibitem[Zeng et~al.(2026)Zeng, Zheng, Zhang, Fang, and Long]{zeng2026hmr}
Jiachen Zeng, Jingcheng Zheng, Linxin Zhang, Dinglong Fang, and Xiao-Xiao Long.
\newblock {HMR-GPT}: Agentic human motion refinement from monocular videos.
\newblock \emph{arXiv preprint arXiv:2612.23863v1}, 2026.

\bibitem[Zhang et~al.(2025)Zhang, Deng, Ma, and Potamias]{zhang2025hawor}
Jinglei Zhang, Jiankang Deng, Chao Ma, and Rolandos~Alexandros Potamias.
\newblock {HaWoR}: World-space hand motion reconstruction from egocentric
  videos.
\newblock In \emph{Proc. IEEE/CVF Conf. on Computer Vision and Pattern
  Recognition (CVPR)}, pages 1805--1815, 2025.

\end{thebibliography}
}
\end{document}